\documentclass[preprint,12pt,authoryear]{elsarticle}

\usepackage{amssymb}

\usepackage{array}
\usepackage{mathtools}
\usepackage{algorithm}
\usepackage{booktabs}
\usepackage{hyperref}
\usepackage{array}
\usepackage{mathtools}
\usepackage{algorithm}
\usepackage[noend]{algpseudocode}
\usepackage{xcolor}
\usepackage{listings}
\usepackage{amsthm}

\algnewcommand\algorithmicforeach{\textbf{for each}}
\algdef{S}[FOR]{ForEach}[1]{\algorithmicforeach\ #1\ \algorithmicdo}
\newcommand{\dottedArrow}[1]{\stackrel{#1}{\cdot\!\!\cdot\!\!\cdot\!\!\cdot\!\!\cdot\!\!\cdot\!\!\cdot\!\!\!\succ}}

\DeclareMathOperator*{\argmin}{arg\,min}
\newcommand{\mli}[1]{\mathit{#1}}

\journal{Expert Systems with Applications}

\begin{document}

\newtheorem{theorem}{Theorem}
\newtheorem{proposition}[theorem]{Proposition}%

\newtheorem{example}{Example}%
\newtheorem{remark}{Remark}%

\newtheorem{definition}{Definition}%

\begin{frontmatter}



\title{A hybrid approach for expressive numeric and temporal planning with control parameters}


\author[1]{Oscar Sapena\footnote{\textit{Email addresses}: ossaver@upv.es, onaindia@dsic.upv.es, emarzal@dsic.upv.es}}
\author[1]{Eva Onaindia}
\author[1]{Eliseo Marzal}

\affiliation[1]{organization={{Valencian Research Artificial Intelligence Institute}, \\ Universitat Politècnica de València},
            addressline={Camino de Vera s/n}, 
            city={Valencia},
            postcode={46022},
            country={Spain}}






\begin{abstract}
Since the release of PDDL 2.1, many planners accepted the challenge of addressing more complicated domains and problems, including both temporal and numeric features for scheduling and resources management. However, very few planners can handle a significant subset of the features that the language allows for modeling. To handle a level of expressiveness sufficient to work with more realistic problems, we have designed NextFLAP (Numeric EXpressions in TFLAP). The planner follows a hybrid approach, which combines a forward partial-order planner with a numeric constraint solver/optimizer. Additionally, we include a new feature, the control parameters, which are relevant for direct modeling numerical quantities and physical properties of objects in the actions, such as 'partially charging of a battery' or 'obtaining a certain amount of resources'. This feature overcomes a limitation of the PDDL language, which is that the parameters of the actions must be objects (finite domain values) and, in no case, numeric variables. In this paper we illustrate the advantages of using these temporal and numeric modelling features and then describe our planning system, NextFLAP, that can handle these domains. We show that NextFLAP is competitive with other state-of-the-art planners and that it generates good-quality plans.
\end{abstract}


\end{frontmatter}

\begin{quote}
\small
Accepted manuscript published in
\textit{Expert Systems with Applications},
242, 122820 (2024).
DOI: \href{https://doi.org/10.1016/j.eswa.2023.122820}
{10.1016/j.eswa.2023.122820}.
This manuscript is made available under the
\href{https://creativecommons.org/licenses/by-nc-nd/4.0/}
{CC BY-NC-ND 4.0} license.
\end{quote}

\section{Introduction}
\label{sec1}

Automated planning has seen huge advances since the generalized adoption of the classical STRIPS classical planning model \cite{kn:McDermott98}, with extensions to temporal planning, numeric planning, planning under uncertainty and multi-agent planning among others \cite{kn:Ghallab04}. In this paper we delve into the research field of \textbf{temporal and numeric planning}, studying the requirements for solving real-world planning problems that deal with time and continuous variables as well as the characteristics and limitations of current state-of-the-art planners when addressing this type of problems.

The progress in automated planning has been largely influenced by the evolution of the popular Planning Domain Definition Language (PDDL). Since the syntax defined in the first version\cite{kn:McDermott98}, the language has further evolved to four more versions. We put the focus on the two subsequent versions, PDDL2.1\cite{kn:Fox03} and PDDL2.2\cite{HoffmannE05,kn:Edelkamp04}, as these are the two versions that introduce the key characteristics for the definition of temporal and numerical planning tasks. Roughly speaking, the temporal and numeric extensions of PDDL2.1 over the classical planning model introduced the durative actions (actions with duration) and numeric variables (also referred to as numeric fluents). We restrict our attention PDDL2.1 level 3 that comprises discretized durative actions, leaving out of the scope of this work the handling of continuous durative actions as well as events and processes, which were further elaborated in PDDL+\cite{FoxL06}.

In discretized temporal actions, conditions are required at the start of the action, at the end of the action, or over the open interval between the start and end point of the action that denotes its duration; effects can occur at the start of the action execution or when the action execution is finalized. Numeric variables allow expressing resources like energy or money as well as other type of quantities. Expressions formed with numeric variables can be used to define instantaneous conditions and changes at the start or end of the duration of actions. Numeric variables also enable expressing 
numeric problem goals (e.g. the objective is a tank to reach a water level greater than 20 l.) \cite{kn:Fox03}.

Most of the current planners adopt a restrictive syntactic form of the temporal and numeric properties that PDDL allows to express. Furthermore, the semantics of discretized durative actions require planners to handle concurrent plans as well as other aspects related to the appearance of timed effects. In general, no planner fully deploys the temporal and numeric capabilities that stem from the modelling features incorporated in PDDL2.1 and PDDL2.2. 

In this paper we aim to present a thorough revision of the temporal and numeric considerations that arise from the introduction of durative actions and numeric variables. We will study the modelling capabilities that emerge from the combination of both features and show that only a few of the existing planning systems support the main temporal and numeric features of PDDL. We then propose a new planning approach to handle domains containing these features plus actions with control parameters. The implemented planner, NextFLAP (Numeric EXpressions in TFLAP), is based on TFLAP  \cite{kn:Sapena18}, a forward partial-order planner that is easily modifiable to support additional functionalities due to the combination of a heuristic search with an SMT (Satisfiability Modulo Theories) solver to deal with numeric constraints. Particularly, we use the Z3 Theorem Prover \cite{kn:Moura08} and demonstrate that this hybrid approach is competitive with other state-of-the-art planners, it has a wider coverage of problems solved and it generates good-quality plans.

The paper is structured as follows. Section \ref{background} presents the background on durative actions and numeric variables in PDDL. In Section \ref{sectionRelatedWork} we survey current state-of-the-art temporal planners and present TFLAP, the planning system on top of which we build our proposal. Section \ref{SectionProblemExample} introduces an illustrative and motivating example. Section \ref{NextFLAP} describes the extensions done on TFLAP to come up with NextFLAP, our new approach for temporal and numeric planning. Section \ref{evaluation} shows the empirical evaluation of NextFLAP versus other temporal planners. Finally, Section \ref{conclusions} concludes with some final remarks and shows possible lines of future work.

\section{Background}
\label{background}

This section is structured as follows: the first part presents the formalization of a PDDL2.1 temporal numeric planning task; the following subsection explains an additional feature, the control parameters, that is not originally included in PDDL; the third subsection summarizes the modelling capabilities that stem from the PDDL semantics. Finally, the last subsection overviews the principal ideas that are commonly used to address heuristic search in classical and numerical planning and which will be used by NextFLAP as well.

\subsection{Temporal numeric planning problem}
\label{formalization}

This section is devoted to presenting a formal definition of a planning problem that follows the PDDL2.1 semantics.

\begin{definition} A \textbf{temporal-numeric planning problem} in PDDL2.1 is represented as a tuple $T=\langle P, F, I, A, G \rangle$, where:

\begin{itemize}
    \item $P$ is the set of Boolean variables or propositions.
    \item $F$ is the set of real-valued numeric variables or fluents.
    \item $I$ is the initial state, a partial assignment over variables $V=P \cup F$.
    \item $A$ is the set of durative actions of the form $a=\langle \textit{dur}$, $\textit{Pre}_\vdash$, $\textit{Pre}_\leftrightarrow$, $\textit{Pre}_\dashv$, 
    $\textit{Eff}_\vdash$, 
    $\textit{Eff}_\dashv \rangle$, where:
    \begin{itemize}
        \item $dur(a)$ is a numeric value between a lower and an upper bound that denotes the duration of the action $a$; the duration of an action defines a time point interval $\left[a_\vdash, a_\dashv \right]$ which corresponds to the start ($\vdash$) and end ($\dashv$) time points of the execution of the action $a$; the value of $dur(a)$ is the length of the interval $\left[a_\vdash, a_\dashv \right]$.
        \item $\textit{Pre}_\vdash(a)$ is the set of conditions that must hold at  $a_\vdash$. 
        \item $\textit{Pre}_\dashv(a)$ is the set of end conditions that must hold at $a_\dashv$.
        \item $\textit{Pre}_\leftrightarrow(a)$ is the set of invariant conditions of $a$ that must hold through the execution of $a$; i.e., through the interval $\left]a_\vdash, a_\dashv \right[$.
        \item $\textit{Eff}_\vdash(a)$ is the set of effects that are produced at $a_\vdash$.
        \item $\textit{Eff}_\dashv(a)$ is the set of effects that are produced at $a_\dashv$.
        
    \end{itemize}
    \item $G$ is the goal condition, a set of propositional conditions and/or conditions over numeric variables.
\end{itemize}
\end{definition}

The set $F$ contains the numeric state variables whose value changes along the progression of the problem solving. The introduction of numeric variables provides a way of measuring parameters that denote resource consumption (e.g. the fuel consumption of a truck) or any other type of quantity, amount or range.

The \textbf{duration of an action} $a$, $dur(a)$, is specified as a conjunction of temporal constraints that constrain the value of $dur(a)$ to some interval. Duration constraints can be expressed following the format:

\begin{equation}
\label{eq:duration}
    \langle dur(a),comp,f\!exp \rangle
\end{equation}

\noindent where $comp \in \{<, \leq, =, >, \geq\}$, and $f\!exp$ is an expression involving arithmetic operators $\{+,-,*,/\}$ over numeric constants and variables in $F$. The value of $dur(a)$ denotes the time elapsed in the interval $\left[a_\vdash, a_\dashv \right]$. The PDDL syntax specifies $dur(a)$ with a special variable \texttt{?duration} within the definition of the action.

The \textbf{set of conditions of an action} $a$, $\textit{Pre}_{x}(a)$, $x \in \{\vdash, \leftrightarrow, \dashv\}$, is a set of propositional or numeric conditions. A propositional condition is a positive literal of the form \texttt{p} (i.e., $p=\texttt{true}$) or a negative literal of the form $\neg \texttt{p}$ (i.e., $p=\texttt{false}$), where $p \in P$. A numeric condition is expressed using the format:

\begin{equation}
\label{eq:conditions}
    \langle f\!exp,comp,f\!exp \rangle
\end{equation}

\noindent where $comp$ and $f\!exp$ have the same meaning as above. In PDDL, the conditions required at $a_\vdash$ are expressed with the time specifier \texttt{at start}, conditions required at $a_\dashv$ are expressed using the time specifier \texttt{at end}, and the conditions in $\textit{Pre}_\leftrightarrow(a)$, required over the interval $\left]a_\vdash, a_\dashv\right[$, are written with the specifier \texttt{over all}. We will refer to the set of numeric conditions as $\textit{Pre}_{x}^{\;n}(a)$. 

As with $\textit{Pre}_{x}(a)$, the \textbf{set of effects of an action} $a$, $\textit{Eff}_{x}(a)$, $x \in \{\vdash, \dashv\}$, can be propositional or numeric. A propositional effect is of the form $p \xleftarrow{} \texttt{true}$ or $p \xleftarrow{} \texttt{false}$, where $p \in P$. Since a closed world is assumed, propositional effects of an action $a$ translate to:

\begin{itemize}
    \item $\textit{Eff}_{x}^{\;-}(a)$, propositions that are deleted in the resulting world state at time point $a_x$.
    \item $\textit{Eff}_{x}^{\;+}(a)$, propositions that are added to the resulting world state at time point $a_x$.
\end{itemize}

The set of numeric effects of an action $a$, which we will refer to as $\textit{Eff}_{x}^{\;n}(a)$, follow the format:

\begin{equation}
\label{eq:effects}
    \langle v,oper,f\!exp \rangle
\end{equation}

\noindent where $v$ refers to a variable in $F$, $oper \in \{{\xleftarrow{}}, {+\!=}, {-\!=}, {*\!=}, {/\!=} \}$, and $f\!exp$ includes now also arithmetic operations with the variable \texttt{?duration}; that is, operations over numeric constants and variables in $F \cup \{\texttt{?duration}\}$. The value $v$ is updated with the value of the numeric expression $f\!exp$ according to the indicated operator (\texttt{assign}, \texttt{increase}, \texttt{decrease}, \texttt{scale-up} or \texttt{scale-down}). In PDDL, the effects that are produced at $a_\vdash$ are written with the time specifier \texttt{at start} and the effects that are produced at $a_\dashv$ are specified with \texttt{at end}.

The tuple $T$ of a temporal numeric planning problem can be optionally extended with an additional parameter, $M$, a \textbf{plan metric} that specifies the criteria on which a plan will be evaluated for a particular problem. $M$ is defined as a metric optimization function over variables $F$. More specifically, $M$ is written as a $f\!exp$ that can also include the special variable \texttt{total-time} denoting the \textit{makespan} (duration) of a plan.

A solution to a problem $T$ is a time-stamped sequence of actions, with associated duration, that transforms the initial state into a state satisfying the goal, respecting all the conditions imposed; a solution is thus defined as 
$\Pi=\langle \langle t_1,a_1,d_1\rangle, \langle t_2,a_2,d_2 \rangle, \dots, \langle t_n, a_n, d_n \rangle \rangle$, where $d_i=dur(a_i)$ and $t_i = a_{i\vdash}$. The duration of the actions is made explicit as the action specifications can be satisfied by various different duration values.

\subsection{Control parameters}
\label{control_parameters}

We devote this section to explain the \textit{control parameters}, a modelling feature proposed by Savas et al in \cite{kn:Savas16} that has not been officially adopted by PDDL. We include this feature because we believe it provides great expressive power to model real-world problems, despite only the POPCORN planner \cite{kn:Savas16} is able to deal with control parameters.

Given a temporal-numeric planning problem, $T=\langle P, F, I, A, G \rangle$, the introduction of \textit{control parameters} extends the definition of the actions $a \in A$ with $C$, a set of local numeric variables, each defined within the scope the action: $a=\langle \textit{dur}, \textit{Pre}_\vdash, \textit{Pre}_\leftrightarrow, \textit{Pre}_\dashv, \textit{Eff}_\vdash, \textit{Eff}_\dashv, C \rangle$. The control parameters of an action $a$, $C(a)$, are therefore specified in the action description and they commonly represent physical quantities.

Since $C(a)$ are numeric variables, they are treated equivalently to the numeric variables $F$. Thus, numeric expressions $f\!exp$ involving variables in $F$ plus the variables defined in $C(a)$ can now be used to model $dur(a)$, the conditions of $a$ or its effects. Likewise, a solution plan $\Pi$ to a problem $T$ must now include the value of the control parameters of the actions in the time-stamped sequence.

Control parameters arise as a way to overcome the limitation imposed by PDDL that action parameters are restricted to values from finite domains. Specifically,  the PDDL syntax states that action parameters must belong to an implicit type except a number. This is a way to ensure that, ignoring duration, there are only finitely many ground action instances and that the planner does not need to choose over arbitrary numeric ranges \cite{kn:Fox03}. However, this prevents the planner from choosing a numeric value to get a desired effect (or intensity of the effect) like, for example, the volume setting, the velocity, the power use or the size of an object. The decision of not incorporating this feature in PDDL is mainly philosophical as PDDL is object-oriented and numbers do not exist as unique and independent objects in the world \cite{kn:Fox03}. Additionally, most current moders planners work with fully grounded representations, which is only feasible if there is only a finite number of actions. 

Numeric variables are often used in planning domains to represent objects like floors in a building, cards from a deck or the used storage space. This can be observed, for example, in domains like \textit{FreeCell}\footnote{\url{https://ipc02.icaps-conference.org/domains.html}}, \textit{Elevators}\footnotemark{},  \textit{Openstacks}\footnotemark[\value{footnote}], \footnotetext{\url{https://ipc08.icaps-conference.org/deterministic/Domains.html}}\textit{Barman}\footnotemark{}, \textit{Cave Diving}\footnotemark[\value{footnote}] \footnotetext{\url{https://helios.hud.ac.uk/scommv/IPC-14/domains_sequential.html}}and \textit{Termes}\footnote{\url{https://bitbucket.org/ipc2018-classical/domains/src/master/sat}}. In these cases, problems are artificially addressed by creating an object for each number and defining the relationships between them (greater or smaller) by means of predicates. In the \textit{Elevators} domain, for example, for a 60-story skyscraper, it is needed to define 60 objects (one per floor) and 1770 literals to represent the relationships between them. When the domain of the parameters is infinite (or very large), a solution like this is unfeasible. In \cite{kn:Savas16}, authors propose as an alternative to restrict the domains of these parameters to some fixed and finite menu of choices but this can obviously cause losing some solutions.

We acknowledge that control parameters is a challenging feature for planners and in this paper we will attempt to provide a feasible solution to handle infinite domain parameters in actions.

\subsection{Modelling capabilities}
\label{modelling_capabilities}

In this section, we briefly present the variety of temporal and numeric features that can be modeled in a planning problem. We focus on the modeling capabilities enabled by PDDL 2.1 and PDDL2.2 versions.

\textbf{1. Variable duration of actions}. Durations are defined with an equality constraint ($=$) or with inequality constraints $\{<, \leq, >, \geq\}$. The first case specifies a single value, while the second case defines a variable action duration as a range of numeric values. It allows the planner to optimize the duration of the actions and work with flexible schedules to satisfy a large number of objectives within a given period of time.

\textbf{2. Non-linear numeric expressions}. There is no requirement in PDDL that an arithmetic expression $f\!exp$ be linear. Many physical magnitudes, like the speed and acceleration of a drone, require the definition of non-linear functions. The lack of support for handling non-linearity limits the real-world problems that can be modeled.

\textbf{3. Numeric goals}. They work equivalently to numeric conditions of actions and follow the same pattern $\langle f\!exp$, $comp$, $f\!exp \rangle$, except that $f\!exp$ contains in this case instantiated fluents; e.g., \texttt{(> (water-level tank34) 20)}. This feature is handled by most of the temporal-numeric planners (see section \ref{sectionRelatedWork} for more details).

\textbf{4. Timed Initial Literals (TILs)}. PDDL2.2 incorporates the specification of TILs, a syntactically simple form of expressing exogenous events that make a fact become true or false at a time point that is known in advance. With TILs we can represent, for example, when a star will be visible or the time of the arrival of a bus at a stop.

\textbf{5. Duration-dependent effects}. They occur when an action specifies a numeric effect that modifies the value of a fluent $v$ with respect to its duration \cite{BajadaFL22}. For example, let $v$ be a variable that represents the fuel of a truck and $a$ an action that moves that truck between two locations. A duration-dependent effect in $a$ would be the decrease of $v$, the fuel of the truck, as a function of the duration of the trip.

\textbf{6. State-dependent duration}. This can be considered as a more expressive way of defining the duration of actions than simply using a constant or a fixed interval duration. In this case, the expression $f\!exp$ that delimits the value of $dur(a)$ involves numeric variables whose values are dependent on the state in which $a$ is applied. For example, let $v$ be a variable that represents the fuel of a truck, and $a$ an action to fill up the fuel tank. In this case, the value of $dur(a)$ will depend on how much empty the tank is at the time of refueling.

\textbf{7. Concurrency}. Concurrency refers to the situation in which one action temporally overlaps with other actions of a plan. Concurrency may happen in a variety of forms being one of the most complex cases when an action has to be applied between the start and end of another action. That is, $a_j$ is concurrently executed within $a_i$ if $a_{i\vdash} \leq a_{j\vdash} \leq a_{j\dashv} \leq a_{i\dashv}$ . 
Some planners fail to handle this type of interactions as they follow a strategy that consists of parallelizing plans that are sequentially computed.

\subsection{Notes on heuristic search in planning}
\label{notes_heuristic_search}

The primary principle for the design of heuristic functions in AI search is problem relaxation. In classical planning, the \textbf{delete relaxation} \cite{kn:Hoffmann03}, that is, ignoring the delete effects of actions, is a common mechanism to create a relaxed version of a planning problem and the most successful method for the automatic generation of planning heuristic functions. Roughly speaking, the idea lies in computing some distance metric from a planning state to the goal in a relaxed version of the planning problem (without the delete effects of actions). Delete relaxation guarantees the monotonicity of the relaxed problem, meaning that variables accumulate values monotonically and so the application of an action never invalidates a previous result.

A Planning Graph is a structure that is used to approximate the reachability of a set of propositions from a given state. Planning graphs are a means to analyzing which propositions are reachable from a state in some number of steps and how to reach them \cite{BlumF97}. The delete relaxation applied to the Planning Graph yields the Relaxed Planning Graph (RPG). Widely-used relaxation heuristics such as $h_{F\!F}$ \cite{kn:Hoffman01,Hoffmann05} are obtained by applying a forward pass to generate a RPG followed by a backward pass to extract a relaxed plan.

Numeric planning is harder than propositional planning, and undecidable in the general case \cite{kn:Malte2002}. Applying the delete relaxation to variables with infinite domains like numeric variables requires using a compact representation of the set of values. The \textbf{interval-based relaxation} (IBR), pioneered by Metric-FF \cite{kn:Hoffmann03}, is the underlying principle that is used in almost all heuristics applied to numeric planning  \cite{kn:Gerevini08, kn:Coles12,ColesCFL13, kn:Scala2016}. 
In IBR, a numeric variable is assigned an interval of values of the real line instead of a single value, representing the set of values that the variable can possibly take.

Following the notation introduced in \cite{kn:Scala2016}, closed intervals are represented with the form $x = [\underline{x}, \overline{x}]$, denoting the lower bound, $\underline{x}$, and upper bound, $\overline{x}$, that a variable $x$ can take. Binary operations in IBR on two closed intervals $x$ and $y$ are defined as follows \cite{kn:Moore09}:

\begin{equation}\label{equationIntervalOps}
\begin{aligned}
x + y = & [\underline{x} + \underline{y}, \overline{x} + \overline{y}] \\
x - y = & [\underline{x} - \overline{y}, \overline{x} - \underline{y}] \\
x * y = & [\min(\underline{x}*\underline{y}, \underline{x}*\overline{y}, \overline{x}*\underline{y}, \overline{x}*\overline{y}), \max(\underline{x}*\underline{y}, \underline{x}*\overline{y}, \overline{x}*\underline{y}, \overline{x}*\overline{y})] \\
x / y = & [\min(\underline{x}/\underline{y}, \underline{x}/\overline{y}, \overline{x}/\underline{y}, \overline{x}/\overline{y}), \max(\underline{x}/\underline{y}, \underline{x}/\overline{y}, \overline{x}/\underline{y}, \overline{x}/\overline{y})], \texttt{if} \; y \neq 0
\end{aligned}
\end{equation}

Other mathematical functions can also be defined. The only requirement for the application of a function is that the result of the interval operation contains every value that would result from applying the mathematical function to any value(s) in the argument interval(s) \cite{kn:Moore09,kn:Scala2016}.

Numeric planners exploit the IBR in different ways to come up with a heuristic function. Metric-FF uses a transformation to Linear Normal Form where the domains of the variables can only increase. Temporal Fast Downward extends the context-enhanced additive heuristic \cite{kn:Eyerich09} to temporal and numeric planning but this heuristic does not account for indirect effects, where an action $a$ indirectly affects a variable $x$ if the effect of another action $a'$ on $x$ depends on a variable $y$ which is changed by $a$. LPRPG \cite{kn:Coles2008} solves this limitation by using a linear program, which is constructed incrementally to capture the interactions between actions. This approach is restricted to actions with linear effects and it is not therefore as general as Metric-FF, but it provides more accurate heuristic guidance in handling metric problems.

The numeric planner EnHSP \cite{kn:Scala2016} solves the problem of cyclic dependencies and supports mathematical functions such as exponentiation, square root and others. This is achieved by adding asymptotic relaxed reachability and a syntactic transformation of the problem that eliminates non-additive state-dependent effects. The rich expressivity of EnHSP comes at the cost of inducing an additional problem relaxation, which degrades the accuracy of the heuristic function.

\section{Related work}
\label{sectionRelatedWork}

Currently, there are quite a few general planners that handle, at least partially, temporal and numerical domains. In the next subsection we will survey the most well-known planners and in Section \ref{TFLAPsection} we will describe the working scheme of TFLAP, the planner that we have taken as a basis to implement our new approach.

\subsection{Current temporal planners}
\label{SubsectionCurrentPlanners}

From the set of publicly available temporal planners, the ones shown in this brief survey have been selected for its wide use in the planning community:

\begin{itemize}
    \item \textit{LPG-td 1.4} \cite{kn:Gerevini10}. LPG is a planner based on local search and planning graphs. Temporal features are handled by splitting each domain action into a pair of instantaneous snap actions, distinguishing its start and end, and setting the appropriate temporal constraints between the corresponding time points.
    \item \textit{ITSAT} \cite{kn:Rankooh15}. As LPG, this planner also divides each temporal action into two starting and ending instantaneous events. The obtained problem is encoded into a SAT formula and checked by a SAT solver.
    \item \textit{MIPS-XXL} \cite{kn:Edelkamp06}. This planner compiles the temporal constraints into Büchi automata that are synchronized with the exploration of the planning problem. Authors propose two exploration strategies: a best-first branch-and-bound weighted heuristic search and an external breadth-first search that exploits secondary memory.
    \item \textit{OPTIC} \cite{kn:Benton12}. It is one of the most versatile planners. It follows the same partial-order forward-planning scheme of a former planner called POPF \cite{ColesCFL10}, which consists in using the frontier state information for heuristic evaluation and for adding temporal constraints. This approach represents a compromise between the total-ordering commitment of standard forward search planners and the least-commitment approach in partial-order planning since it only commits to ordering choices that ensure consistency of the plan.
    \item \textit{POPCORN} \cite{kn:Savas16,Savas18}. It is an extension of OPTIC planner to deal with control parameters. It checks the numeric consistency of every visited state using linear programming.
    \item \textit{SGPlan 5.2.2} \cite{kn:Chen06}. SGPlan partitions the planning problem into smaller subproblems, each with its own subgoal, and resolves the inconsistencies between solutions. Its efficiency is largely due to the sequential calculation of plans for their subsequent temporal parallelization.
    \item \textit{TAMER} \cite{Valentini20}: TAMER is a temporal planner employing algorithms based on heuristic search and Satisfiability Modulo Theory. Its focus is to support advanced features like intermediate conditions and effects and simulated effects.
    \item \textit{TFD} \cite{kn:Eyerich09}. It is based on the Fast Downward planning system \cite{Helmert06} and uses an adaptation of the context-enhanced additive heuristic to guide the search in the temporal state space induced by the given planning problem.
    \item \textit{TFLAP} \cite{kn:Sapena18}. It is a heuristic forward partial-order planner that follows the least-commitment principle of partial-order planning more closely than other similar planners such as OPTIC. In Section \ref{TFLAPsection} we describe TFLAP in detail as we build our approach on top of this planner. 
    \item \textit{TLP-GP} \cite{kn:Maris08}. It constructs a simplified planning graph until the goals are attained. Then, it establishes temporal constraints between actions and searches backward for a solution plan in the graph using a disjunctive temporal constraint solver. If the search fails, the graph is extended to the next level and the search is restarted.
    \item \textit{YAHSP3} \cite{kn:Vidal2014}. It is a forward state-space heuristic search planner that embeds a look-ahead policy based on an analysis of relaxed plans.
\end{itemize}

Both TAMER and LPG are currently integrated into UPF (Unified Planning Framework)\footnote{\url{https://www.ai4europe.eu/research/ai-catalog/unified-planning-framework}}. The purpose of this library is to provide an abstraction layer for planning technology. NextFLAP will also be integrated into UPF at the end of 2023\footnote{\url{https://github.com/aiplan4eu/up-nextflap}}.

The temporal features supported by the planners are generally aimed at solving the problems proposed in the International Planning Competitions\footnote{\url{https://www.icaps-conference.org/competitions/}} (IPC). We undertook an experimental evaluation to test the planners with small examples that exhibit the aforementioned temporal and numeric capabilities. For this purpose, We manually generated simple planning problems with only one or two actions. Table \ref{tabPlannerFeat} shows the planners that can cope with the seven capabilities explained in Section \ref{modelling_capabilities} plus the control parameters (last column in Table \ref{tabPlannerFeat}).

\begin{table}[h]
\begin{center}
\begin{minipage}{0.825\textwidth}
\caption{Planning features handled by current temporal planners.}\label{tabPlannerFeat}
\begin{tabular}{lcccccccc}
\toprule
Planner & 1 & 2 & 3 & 4 & 5 & 6 & 7 & 8 \\
\midrule
ITSAT & no & no & no & no & no & no & \textbf{yes} & no \\
LPG-td & no & no & \textbf{yes} & \textbf{yes} & \textbf{yes} & no & no & no \\
MIPS-XXL & no & no & \textbf{yes} & \textbf{yes} & \textbf{yes} & no & \textbf{yes} & no \\
OPTIC & \textbf{yes} & no & \textbf{yes} & \textbf{yes} & \textbf{yes} & \textbf{yes} & \textbf{yes} & no \\
POPCORN & \textbf{yes} & no & \textbf{yes} & \textbf{yes} & \textbf{yes} & \textbf{yes} & \textbf{yes} & \textbf{yes} \\
SGPlan & no & no & \textbf{yes} & no & no & \textbf{yes} & no & no \\
TAMER & \textbf{yes} & no & \textbf{yes} & \textbf{yes} & no & \textbf{yes} & \textbf{yes} & no \\
TFD & no & \textbf{yes} & \textbf{yes} & no & no & \textbf{yes} & \textbf{yes} & no\\
TFLAP & no & no & \textbf{yes} & \textbf{yes} & no & no & \textbf{yes} & no \\
TLP-GP & no & no & no & no & no & no & no & no \\
YAHSP3 & no & no & no & no & no & no & \textbf{yes} & no \\
\bottomrule
\multicolumn{1}{r}{1} & \multicolumn{8}{l}{Variable duration (duration inequalities).} \\
\multicolumn{1}{r}{2} & \multicolumn{8}{l}{Non-linear numeric conditions/effects.} \\
\multicolumn{1}{r}{3} & \multicolumn{8}{l}{Numeric goals.} \\
\multicolumn{1}{r}{4} & \multicolumn{8}{l}{Timed initial literals.} \\
\multicolumn{1}{r}{5} & \multicolumn{8}{l}{Duration-dependent effects.} \\
\multicolumn{1}{r}{6} & \multicolumn{8}{l}{State-dependent duration.}\\
\multicolumn{1}{r}{7} & \multicolumn{8}{l}{Concurrency.} \\
\multicolumn{1}{r}{8} & \multicolumn{8}{l}{Control parameters.} \\
\end{tabular}
\end{minipage}
\end{center}
\end{table}

Many of the planners in Table \ref{tabPlannerFeat} come up as the result of extending a classical planner to handle the most basic features of PDD2.1.

These features include, for instance, fixed action duration (note that only three planners, OPTIC, POPCORN and TAMER, can cope with variable duration) or linear numeric expressions (only the planner TFD can handle problems with non-linear expressions, specifically problems that include a division between numeric variables).

Only five of the analyzed planners are able to handle actions with state-dependent duration. Concurrency, however, is handled correctly by 73\% of the studied planners. For this feature we tested domains like \textit{MatchCellar}\footnote{\url{https://helios.hud.ac.uk/scommv/IPC-14/domains_temporal.html}} or \textit{Borrower} \cite{kn:Coles12}, which present interesting temporal interactions between multiple actions. Moreover, only 54.5\% of the studied planners handle Timed Initial Literals (TILs).

We also included the \textit{Control parameters} (feature 8 in Table \ref{tabPlannerFeat}) as it is a feature that we want to address in our proposal. As said above, they are not a standard feature and only the POPCORN planner is able to handle them.

We can conclude that OPTIC is fairly versatile to work with complex temporal and numeric planning problems. POPCORN includes support for control parameters but sacrifices performance in return since it makes very frequent use of the linear program IBM ILOG CPLEX Optimizer. Currently, the version of CPLEX required by POPCORN is not available for downloading and authors no longer provide support for this planner, so we did not have the chance to test it (the characteristics of POPCORN shown in the table have been deduced from the publications).

\subsection{TFLAP planner}
\label{TFLAPsection}

TFLAP is a very competitive state-of-the-art planner, as the results of the last IPC \footnote{\url{https://ipc2018.bitbucket.io/}} shows \cite{CashmoreMZ20}. This partly motivates our decision to opt for this planner to come up with our proposal. Besides our familiarity with the planner, TFLAP has also been applied to industrial scenarios \cite{Bezrucav21,Bezrucav22}

\begin{figure}[h]
\centering
\includegraphics[width=0.75\textwidth]{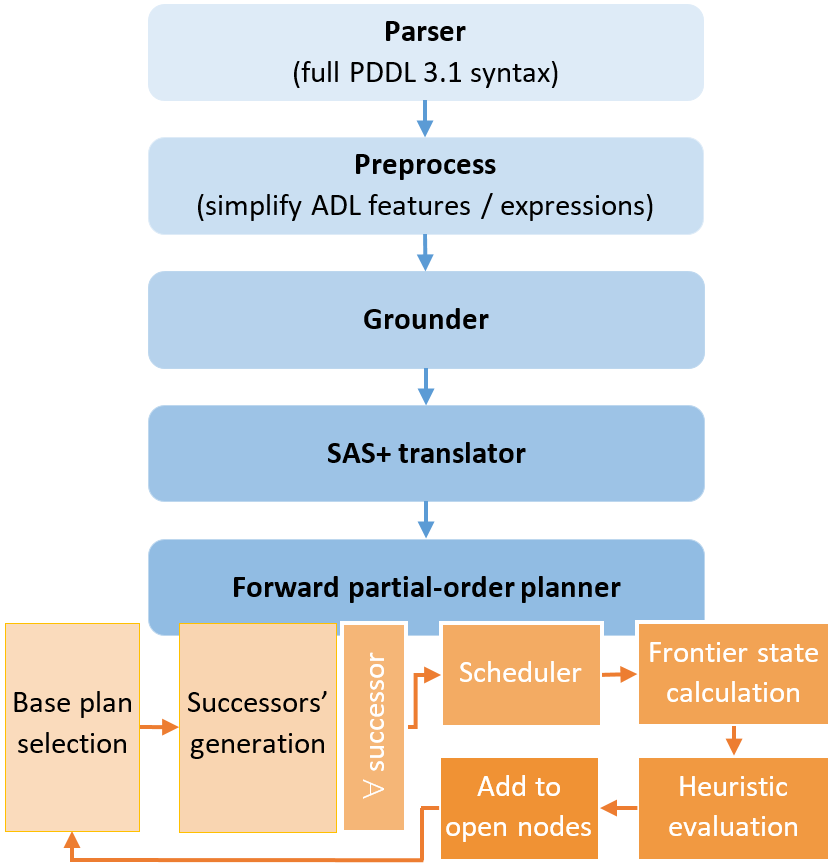}
\caption{Working scheme of TFLAP.}\label{figTFLAPscheme}
\end{figure}

TFLAP is a modular partial-order planner implemented in C++. Its main components can be seen in Figure \ref{figTFLAPscheme}. Initially, the domain and problem files of the temporal-numeric planning problem are sent to the parser module. Then, the information is preprocessed, grounded and translated to the SAS+ formalism \cite{kn:Backstrom95}. Although these modules can work with full PDDL 3.1 syntax, the planning module only supports the features shown in Table \ref{tabPlannerFeat} for TFLAP.

TFLAP implements a heuristic search where a node of the search space is a partial-order plan. The starting node is a plan with a dummy action that represents the initial state. A dummy action is also included for each TIL defined in the problem. This action begins at time 0, its duration is the scheduled time of the TIL, and the literal is the \texttt{at-end} effect of the dummy action. TFLAP applies the following steps at each iteration of the search until a solution plan is found:

\begin{enumerate}
  \item It selects the best node, called \emph{base plan}, from the set of open nodes following an evaluation function.
  \item It generates all possible children of the base plan. TFLAP considers that a plan is a valid child if a) the child plan adds a new action to the base plan, b) the conditions of the newly added action are supported with existing actions in the base plan by inserting the corresponding causal links, and c) all threats are solved through promotion or demotion by adding new ordering constraints.
  \item TFLAP schedules the actions in the children nodes, determining the start time and end time of each action in the plan. If no valid schedule is found then the successor does not meet the temporal constraints and it is discarded.
  \item The schedule of a node is used to calculate the frontier state; i.e., the state resulting from executing the plan comprised in the node.
  \item Child nodes are evaluated using state-based heuristics, which are computed on the frontier states of the nodes.
  \item Finally, the child plans are added to the set of open nodes.
\end{enumerate}

The current version of TFLAP uses two classical heuristic functions to evaluate the nodes:

\begin{itemize}
  \item $h_{FF}$ \cite{kn:Hoffman01}, which returns the number of actions in a relaxed plan that ignores the delete effects of the actions.
  \item $h_{Land}$, a heuristic that computes a landmark graph and estimates the goal distance through the number of landmarks that still
  need to be achieved from the state being evaluated \cite{kn:Hoffman04,kn:Sebastia06}.
\end{itemize}

The set of open nodes is stored in two different queues, one for each heuristic function ($h_{FF}$ and $h_{Land}$). The nodes in the two queues are sorted by $f(n) = g(n) + 2*h(n)$, where $g(n)$ is the cost of node $n$ in terms of the number of actions, and $h(n)$ is the corresponding heuristic value of the node. TFLAP applies an alternation of heuristics: the most promising state is selected according to the currently used heuristic, completely ignoring the other heuristic estimate \cite{RogerH10}, and switching the heuristic function when no improvement in two consecutive base plans is obtained.

\section{Motivating problem example}
\label{SectionProblemExample}

This section presents a simple robot navigation example to illustrate the temporal and numeric modeling capabilities that we intend to handle. 

\begin{figure}[h]
\centering
\includegraphics[width=0.6\textwidth]{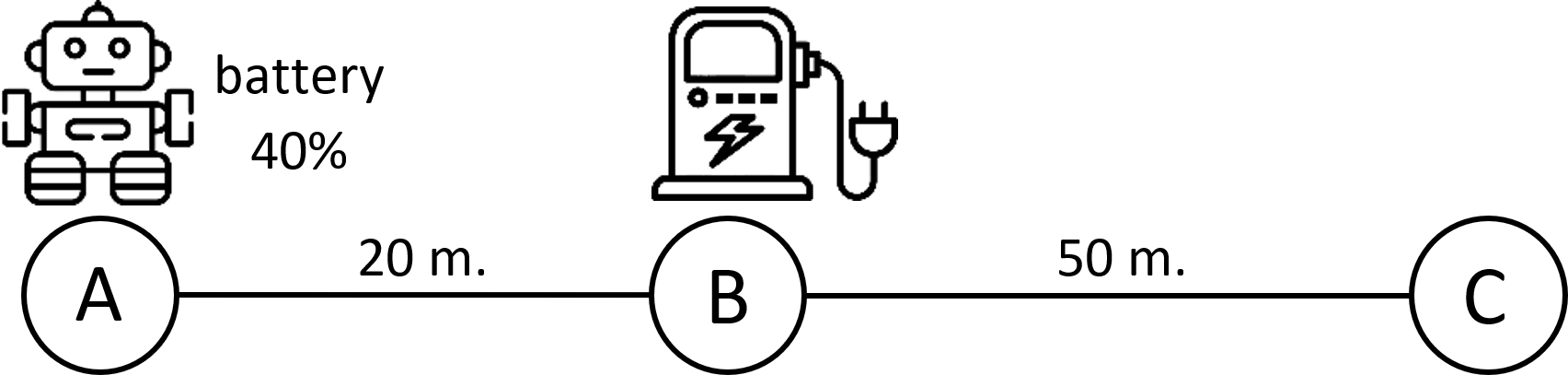}
\caption{Initial state of the navigation robot example problem.}\label{figInitialState}
\end{figure}

Suppose that we have a robot that can move between different locations. These movements consume battery (0.5\% per walked meter) and there is a docking station in one location where the robot can recharge the battery. A small example of an initial state for this navigation domain is shown in Figure \ref{figInitialState}. There are three locations, \texttt{A}, \texttt{B} and \texttt{C}. The robot is initially in \texttt{A} with a 40\% of battery level. The docking station is in \texttt{B}. Distances between locations can also be observed in the figure. The goal is for the robot to reach location \texttt{C} with at least 50\% of battery. 

\begin{figure}[h]
\centering
\includegraphics[width=0.75\textwidth]{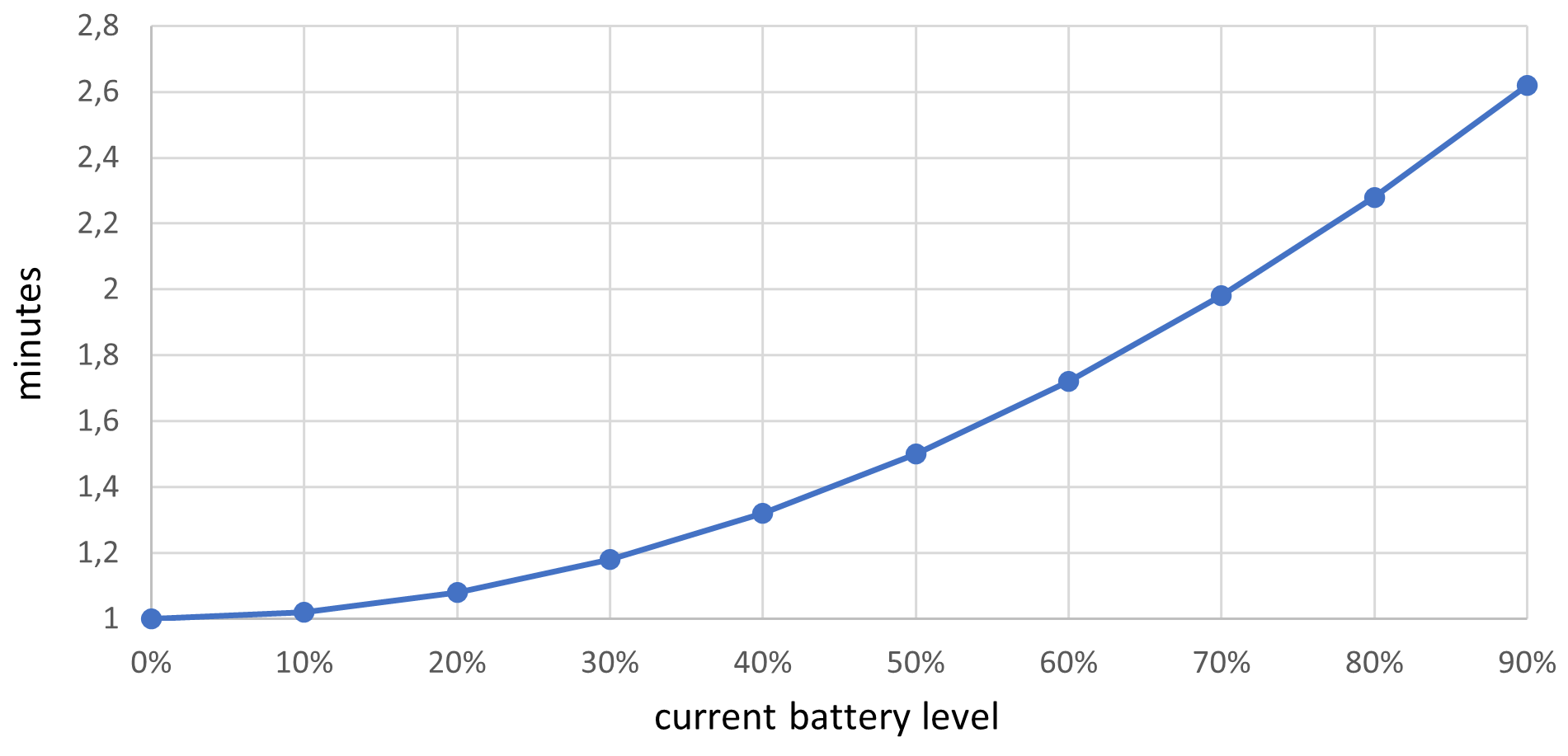}
\caption{Time taken to charge 1\% of battery depending on the current battery level.}\label{figCharge}
\end{figure}

The robot decides how long to stay attached to the docking station (from 1 to 100 minutes) and also the percentage of battery it wants to reach. The charging duration is not linear since the rate of charging the battery is slower the closer the battery is to its maximum charge. We model the charging time (in minutes) according to the following function:

\begin{equation}
dur = level + percentage * level^2 / 5000 
\label{eqChargingTime}
\end{equation}

\noindent where $level$ is the battery level at the start of recharging operation and $percentage$ is the percentage increase in the charge that is intended to accomplish (so the resulting level after charging will be $level + percentage$). Figure \ref{figCharge} shows the non-linear behaviour that stems from the Formula \ref{eqChargingTime}. The figure shows the time needed to recharge 1\% of the battery depending on the current level of the battery: when the battery is fully uncharged, it takes 1 minute to charge 1\%; however it needs 2.62 minutes when the battery level is at 90\% of its capacity.

\begin{figure}[ht!]
\footnotesize\begin{verbatim}
(:durative-action attach
:parameters (?r - robot ?loc - location)
:duration (and (>= ?duration 1) (<= ?duration 100)) 
:condition (and (at start (not (attached-to-station ?r)))
                (at start (station-at ?loc))  
                (over all (robot-at ?r ?loc)))
:effect (and (at start (attached-to-station ?r)) 
             (at end (not (attached-to-station ?r)))))

(:durative-action charge
:parameters (?r - robot ?loc - location)
:control (?percentage - number)
:duration (= ?duration (+ ?percentage (/ (* (battery-level ?r) 
                       (* (battery-level ?r) ?percentage)) 5000)))
:condition (and (over all (robot-at ?r ?loc)) 
                (over all (attached-to-station ?r))
                (at start (< (battery-level ?r) 100)) 
                (at start (> ?percentage 0))
                (at start (<= ?percentage (- 100 (battery-level ?r)))))
:effect (at end (increase (battery-level ?r) ?percentage)))

(:durative-action move
:parameters (?r - robot ?loc-from - location ?loc-to - location)
:duration (= ?duration (/ (distance ?loc-from ?loc-to) 0.1)) 
:condition (and (at start (robot-at ?r ?loc-from))
                (at start (path ?loc-from ?loc-to))
                (at start (>= (battery-level ?r)
                          (/ (distance ?loc-from ?loc-to) 2))))
:effect (and (at start (not (robot-at ?r ?loc-from))) 
        (at end (robot-at ?r ?loc-to))
        (at end (decrease (battery-level ?r) 
                (/ (distance ?loc-from ?loc-to) 2)))))
\end{verbatim}
\caption{Main actions in the robot domain example.} \label{figProblemExmaple}
\end{figure}

The actions that the robot can perform, written in PDDL syntax, are shown in Figure \ref{figProblemExmaple}. These actions use a wide range of the temporal and numeric features that we seek to include in our proposed planning system:

\begin{itemize}
    \item \texttt{attach}: this action expresses the act of the robot being attached to the docking station. The action requires duration inequalities as the time spent at the station ranges from 1 to 100 minutes.
    \item \texttt{charge}: this is the action for the robot to recharge its battery, which duration is a non-linear function over the current level of the battery. It defines a control parameter, $percentage$, which represents the percentage of battery to recharge. This action also involves a complex concurrency relationship since recharging is done while the robot is at docking the station; i.e., within the duration of the \texttt{attach} action.
    \item \texttt{move}: the robot navigates from one location to another. This action consumes battery (0.5\% per traveled meter).
\end{itemize}

This small temporal-numeric planning problem is currently a challenge for existing planners. Even ignoring the control parameters, none of the planners discussed in Section \ref{sectionRelatedWork} can handle this problem. Our planner, NextFLAP, is designed to solve problems with the level of expressiveness shown in this example and with a performance similar to other state-of-the-art planners. 

\section{Planning and search in NextFLAP}
\label{NextFLAP}

NextFLAP builds on top of TFLAP, which provides a great flexibility to deal with concurrent problems and support additional features. However, TFLAP only supports a few temporal-numeric features due to a very simple management of the numeric variables:

\begin{itemize}
    \item It does not maintain numeric causal links. The validity of a plan is only checked when the goal is achieved through simulation of the plan execution. This makes numeric conflicts to be detected very late in the search.
    \item It only allows actions with a fixed duration.
    \item The search is almost blind for problems with a strong numeric component because numeric variables are not taken into account in the heuristic functions.
\end{itemize}

NextFLAP overcomes these limitations by introducing numeric causal links as well as interval-based representations for the numeric variables, the duration of actions and the control parameters. Our planner uses the Z3 Theorem Prover \cite{kn:Moura08}, a cross-platform SMT solver widely used for software verification, for the assignment of values to numeric variables and for validating the consistency of the plans. The top-level search algorithm of NextFLAP is depicted in Algorithm \ref{alg:NextFLAP}.

\begin{algorithm}[!t]
\begin{small}
\begin{minipage}{\linewidth}\centering
\caption{High level search algorithm of NextFLAP}\label{alg:NextFLAP}
\begin{flushleft}
    \textbf{Input:} A temporal-numeric planning problem $T=\langle P, F, I, A, G \rangle$ \\
    \textbf{Output:} solution plan $\Pi_{solution}$
\end{flushleft}
\begin{algorithmic}
\State $\Pi_{solution} \gets$ None
\State $open\_nodes \gets \{I\}$ \Comment{The initial plan represents the initial state}
\While{$\Pi_{solution} =$ None $\wedge \; open\_nodes \neq \emptyset$}
    \State $\Pi_{base} \gets \argmin_{\Pi_i \in open\_nodes}(g(\Pi_i) + 2*h(\Pi_i))$ \Comment{Most promising node}
    \State $open\_nodes \gets open\_nodes - \{\Pi_{base}\}$ \Comment{Remove it from open nodes}
    \State $A_{next} \gets \{a_i \in A / a_i$ can be supported by the last action added to $\Pi_{base}\}$
    \State $A_{sibling} \gets \{$last action added to $\Pi_i, \forall \Pi_i \in$ sibling plans of $\Pi_{base}\}$
    \State $Suc\_plans \gets \{$all possible threat-free plans that add $a_i$ to $\Pi_{base}, \forall a_i \in A_{next}\} \bigcup \; \{\Pi_j / \Pi_j$ adds $a_j$ to $\Pi_{base}$ along with its causal links and orderings from its corresponding sibling plan, $\forall a_j \in A_{sibling}\}$ \footnote{In partial-order planning, an action can be inserted anywhere in the plan, not only at the end. Generating a successor node for each applicable action in all possible positions is, in general, unfeasible. We have empirically verified that it is sufficient to analyze the actions that are applicable with the last inserted action of the base plan plus the last inserted actions of its sibling nodes. A more detailed discussion on this issue is exposed in section \ref{NextFLAPproperties} }
    \ForEach{$\Pi_i \in Suc\_Plans$} \Comment{Successor plans of $\Pi_{base}$}
        \If{$\Pi_i$ is solution}
            \If{$\Pi_i$ validation with Z3 is correct}
                \State $\Pi_{solution} \gets \Pi_i$
            \Else
                \State Validate $\Pi_i$ ancestors with Z3, eliminating invalid ones and their descendants
            \EndIf
        \Else
            \State $S_{\Pi_i} \gets$ frontier state of $\Pi_i$
            \State Estimate the cost of achieving $G$ from $S_{\Pi_i}$ \Comment{$h(\Pi_i)$}
            \State $open\_nodes \gets open\_nodes \cup \{\Pi_{i}\}$ \Comment{Add it to open nodes}
        \EndIf
    \EndFor
\EndWhile
\end{algorithmic}
\end{minipage}
\end{small}
\end{algorithm}

This section is organized as follows. Section \ref{plan_structure} presents the components of a search node (plan) in NextFLAP. Section \ref{outline} outlines the search algorithm and explains how we calculate the frontier state of a plan in order to apply the heuristic function in such a plan. Section \ref{heuristic_function} presents the heuristic function used in NextFLAP and Section \ref{Z3} exposes the use of the Z3 solver for validating the plans. Finally, Section \ref{NextFLAPproperties} discusses the theoretical properties of NextFLAP.

\subsection{Plan structure in NextFLAP}
\label{plan_structure}

As commented above, TFLAP, and so NextFLAP, is a heuristic forward partial-order planner that conducts a search in a plan-based space. In the following, we explain the structure of a plan as well as the mechanism to deal with the numeric variables within a plan.

In temporal partial-order planning (POP), the start and end time of the actions become the key entities of the plan as conditions (effects) are required (produced) at those time points. Dealing with temporal and numeric features in NextFLAP implies defining the appropriate temporal/numeric relationships between the time points of the actions in a plan. An action $a$ is composed of two time points, its start, $a_\vdash$, and its end time point, $a_\dashv$. Additionally, \texttt{over all} conditions, $\textit{PRE}_{\leftrightarrow}$, are required throughout the open interval defined by the start and end of the action.

NextFLAP operates on partial-order plans. The two key POP operations are (1) introducing an action in the plan to satisfy a precondition of another action; and (2) solving the conflicts between the actions of the plan \cite{kn:Ghallab04}.

\begin{definition}[Causal link] Let $a$ and $a'$ be two actions in a plan. A causal link is a relation between the time points of the two actions, $a_x$ and $a'_y$, such that $x, y \in \{\vdash, \dashv\}$, represented by $a_x \xrightarrow{z} a'_y$, meaning that the condition $z \in \textit{PRE}_y(a')$ is supported by an effect in $\textit{EFF}_x(a)$. The action $a$ is said to be the producer action and $a'$ the consumer action.
\end{definition}

To support an over-all condition $z \in \textit{PRE}_{\leftrightarrow}(a')$ by an effect in $\textit{EFF}_x(a)$, two causal links are necessary, one for the start of the action, $a_x \xrightarrow{z} a'_\vdash$, and one for the end, $a_x \xrightarrow{z} a'_\dashv$. This ensures that the condition $z$ holds for the entire duration of the action $a'$.

A causal link between time points $a_x$ and $a'_y$ implicitly establishes an ordering between them as the producer point $a_x$ must be ordered before the consumer $a'_y$. The supported condition, $z$, can be either a proposition, a negated proposition\footnote{Our planner supports negated conditions, like \texttt{(not (attached-to-station ?r))} in the \texttt{attach} action (see Figure \ref{figProblemExmaple}).}, or a numeric variable that participates in a condition. In the latter case, the causal link indicates that the value of the variable that is used to verify the numeric conditions in $\textit{PRE}_y^{\;n}(a')$ results from the application of the effects $\textit{EFF}_x^{\;n}(a)$.

\begin{definition}[Threat]
A threat represents a conflict between a time point in the plan and a causal link. A time point $a''_w$, $w \in \{\vdash, \dashv\}$, causes a threat over a causal link $a_x \xrightarrow{z} a'_y$ if $a''_w$ is unordered with respect to $a$ and $a'$, and:

\begin{itemize}
    \item  $z$ is a positive proposition and $z \in \textit{Eff}_{w}^{\;-}(a'')$; i.e., proposition $z$ is deleted at time point $a''_w$, or
    \item $z$ is a negated proposition and $z \in \textit{Eff}_{w}^{\;+}(a'')$; i.e., proposition $z$ is added at time point $a''_w$, or
    \item $z$ is a numeric variable and the value of $z$ is updated through $\textit{Eff}_{w}^{\;n}(a'')$.
\end{itemize}
\end{definition}

Note that this definition of threat protects numerical causal links from simultaneous effects modifying the value of the involved variable. Simultaneous modifications on a variable are permitted in PDDL when its final value is not affected by the order of the updates. This functionality is not currently implemented in NextFLAP. We intend to overcome this limitation in a future NextFLAP version.


This is due to OPTIC allows the barrel to be emptied while recharging the battery. On the contrary, NextFLAP cannot execute two actions that modify the same numeric variable (the battery level in this case) simultaneously. This, which is permitted when the order of the variable updates does not affect the final value of the variable, is a limitation of NextFLAP that we will try to overcome a future version.

A threat can be solved by \emph{promoting} or \emph{demoting} the threatening time point ($a''_w$) with respect to the causal link. Specifically, promotion implies introducing an ordering constraint of the form $a''_w \dottedArrow{} a_x$, and demotion implies introducing the ordering constraint $a'_y \dottedArrow{} a''_w$. Unlike causal links, an ordering constraint only sets the order of happening of the two time points, without establishing any relation of causality between them.

\begin{definition}[Partial-order plan]
A partial-order plan is a tuple $\Pi = \langle \Delta, OR, CL \rangle$.
$\Delta \subseteq A$ is the set of actions in $\Pi$. $OR$ is a set of ordering constraints on the time points of actions in $\Delta$ and $CL$ is a set of causal links. For a plan to be valid, all the conditions of the actions in the plan must be supported by causal links and it must not contain threats.
\end{definition}

The initial state $I$ of a planning problem is modeled in NextFLAP as a dummy action without conditions and whose \texttt{at-end} effects include the facts of $I$. The problem goal $G$ is also a dummy action without effects and whose \texttt{at-start} conditions are the conditions specified in $G$. These two dummy actions have a negligible duration (we use an epsilon constant, $\epsilon$, to represent the minimum possible duration). The Timed-Initial Literals (TILs) that may appear in a problem are also  dummy actions starting at time zero and with a duration equal to the instant at which their effects occur.

\begin{figure}[h]
\centering
\includegraphics[width=\textwidth]{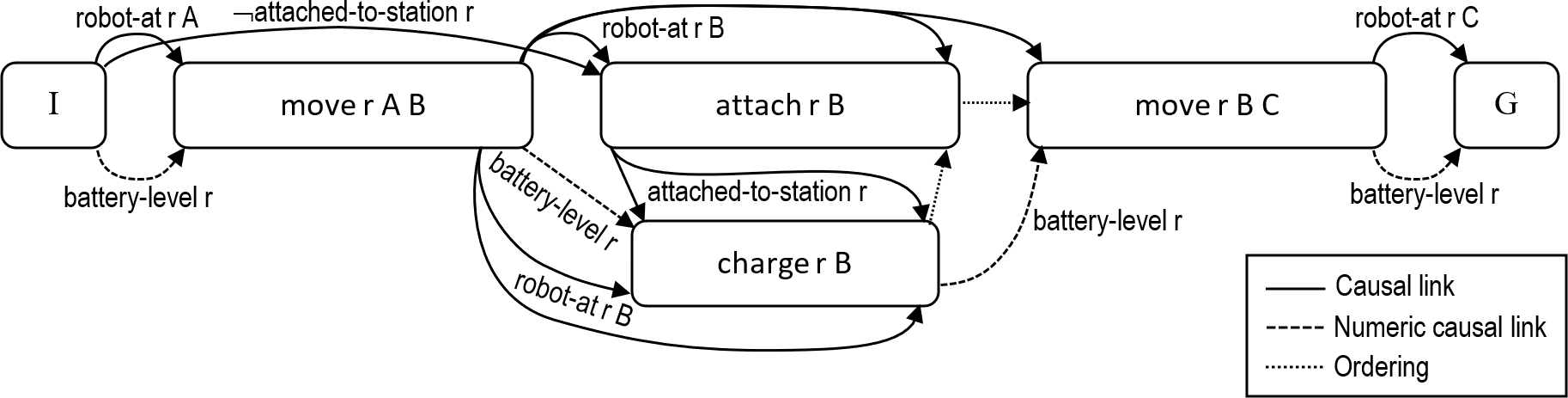}
\caption{Structure of the solution plan for the robot example problem.}\label{figCausalLinks}
\end{figure}

The structure of the solution plan for the robot problem example described in Section \ref{SectionProblemExample} is shown in Figure \ref{figCausalLinks}. It shows the propositional causal links (solid lines) and the numerical ones (dashed lines). Additionally, two orderings have been added to resolve the threats (dotted lines):   

\begin{itemize}
    \item The end of the action \texttt{(charge r B)} is set to be ordered before the end of action \texttt{(attach r B)} since the proposition \texttt{(attached-to-station r)} is deleted at the end of \texttt{(attach r B)}, and so it is threatening the causal link $\texttt{(attach r B)}_\vdash \xrightarrow{\texttt{attached-to-station r}} \texttt{(charge r B)}_\dashv$.
    \item The end of \texttt{(attach r B)} is ordered before the start of \texttt{(move r B C)} because \texttt{(robot-at r B)} is deleted at the start of \texttt{(move r B C)}, and so it is threatening the causal link $\texttt{(move r A B)}_\dashv \xrightarrow{\texttt{robot-at r B}} \texttt{(attach r B)}_\dashv$.
\end{itemize}

\subsection{Outline of the search algorithm}
\label{outline}

NextFLAP extends the A* search of TFLAP to handle numeric variables. The search starts with an initial plan, $\Pi_0$, that only contains one dummy action for the initial state, $I$, and one for each of the TILs. Regarding the goal $G$, a dummy action is available to be inserted in a plan when the solution plan is found.

\textbf{Node expansion}. NextFLAP expands a given node $\Pi_i$ by adding all possible actions that can be supported with the actions of $\Pi_i$ and solving the corresponding threats. Thus, we consider that $\Pi_j$ is a child of $\Pi_i$ if the following conditions are met:

\begin{itemize}
    \item $\Pi_j$ adds a new action $a_j$ to $\Pi_i$, i.e., $\Delta_j = \Delta_i \cup \{a_j\}$.
    \item All conditions of $a_j$ are supported with the actions of $\Pi_i$ by inserting the corresponding causal links.
    \item All threats in $\Pi_j$ are solved through promotion or demotion by adding new ordering constraints.
\end{itemize}

\textbf{Node selection}. In order to select the next node to be expanded, NextFLAP applies a standard heuristic function $f(n) = g(n) + h(n)$ \cite{kn:Russel09} to estimate the cost of reaching the goal $G$ from the partial plan comprised in node $n$. Plans in the list of open nodes are ordered by decreasing $f$-value. The component $g(n)$ is the cost to reach the node $n$ measured as the number of actions of the plan in $n$. The component $h(n)$ is an estimate of the cost (in the number of actions) to reach $G$ from the plan in node $n$. It is worth noting that NextFLAP uses a state-based heuristic as this type of heuristic is typically far more informed than classical POP-based heuristics \cite{GereviniS96, WilliamsonH96}. This implies that NextFLAP must calculate the \textit{frontier state} out of the partial-order plan in node $n$ so as to be able to apply $h(n)$. The details of the design of this heuristic function are exposed in Section \ref{heuristic_function}. In the following, we focus on how to calculate the frontier state of a plan.

\begin{definition}[State]
A state is an assignment over the variables $V = P \cup F$, where:
\begin{itemize}
    \item Propositional variables ($P$) are assigned Boolean values.
    \item Numeric variables ($F$) are assigned an interval $[\underline{d},\overline{d}], \underline{d},\overline{d} \in \mathbb{R}$.
\end{itemize}
\end{definition}

\textbf{Frontier state of a plan}. Given a partial-order plan $\Pi = \langle \Delta, OR, CL \rangle$, the frontier state of $\Pi$, $S_\Pi$, is the state resulting from applying the effects at each time point of $\Pi$ following a topological order. A time point $a_x$, $x \in \{\vdash, \dashv\}$, is ordered before another time point $a'_y$, $y \in \{\vdash, \dashv\}$, when a) there is a causal link $a_x \xrightarrow{z} a'_y \in CL$,  or b) there is an ordering $a_x \dottedArrow{} a'_y \in OR$, or c) $a_x$ and $a'_y$ are the start and end of the same action, respectively.

Note that even though various topological orderings are valid, it is not possible to obtain different frontier states for the same plan: the use of a numerical variable, whether in a duration specification, a condition, or an effect, requires a causal link to be established with the needy action and with the time point (start or end) where the value of the variable is generated. The topological ordering must respect both causal links and orderings, preventing this situation from happening.

The frontier state is calculated by sequentially applying the effects specified at the time points in the topological ordering. The first time point is always the dummy action representing the initial state (the start of this action is not considered since it has no effects). Applying its effects we obtain a first state $S_0$ equal to the initial state $I$. We then proceed to the next time point of the linear order and apply its effects to obtain a new state $S_1$. In general, the effects at a given time point $a_x$ on a state $S_i$ are applied as follows:

\begin{itemize}
    \item Negative propositional effects are assigned a \textit{false} value: $S_{i+1} \Leftarrow S_i - \{p_j\} \cup \{\neg p_j\}, \forall p_j \in \textit{Eff}^-_x(a)$.
    \item Positive propositional effects are assigned a \textit{true} value: $S_{i+1} \Leftarrow S_i - \{\neg p_j\} \cup \{p_j\}, \forall p_j \in \textit{Eff}^+_x(a)$.
    \item A numeric effect  $\langle v, op, f\!exp \rangle \in \textit{Eff}^{\;n}_x(a)$, $op \in \{{\xleftarrow{}}, {+\!=}, {-\!=}, {*\!=}, {/\!=} \}$, updates the lower and upper bound of variable $v$ in $S_{i+1}$ using the interval-based arithmetic described in Eq. \ref{equationIntervalOps}. Specifically, the interval value of $v$ is updated according to $op$, the values of the variables in $S_{i}$, the control parameters of $a$ if they appear in $f\!exp$, and the value of $dur(a)$ in case $f\!exp$ expresses a duration-dependent effect.
\end{itemize}

\begin{figure}[h]
\centering
\includegraphics[width=\textwidth]{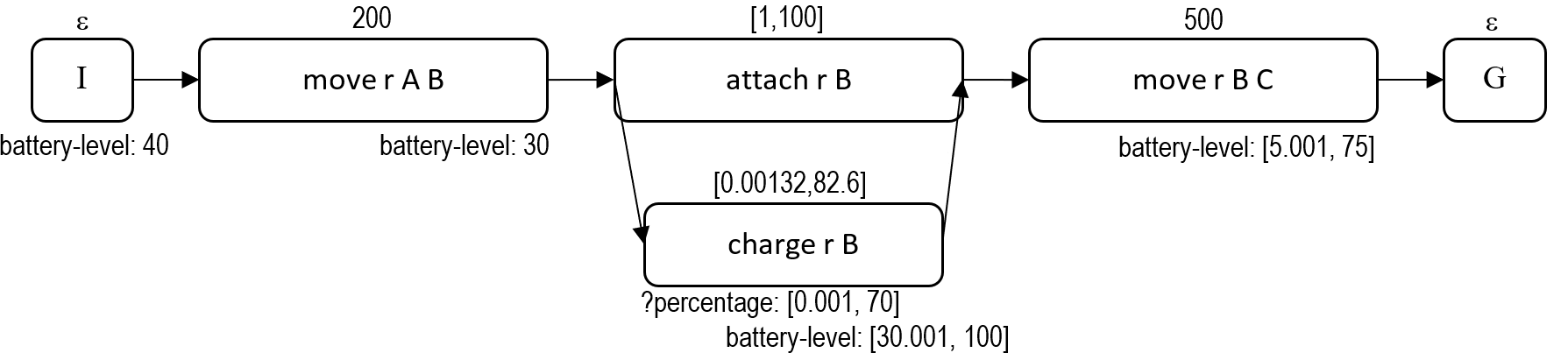}
\caption{Value assignment in the solution plan for the robot example problem. On the top of each action we show its duration. Below the actions, we show the value updates of the numeric variables and control parameters.}\label{figIntervals}
\end{figure}

The resulting state after applying the effects of the last time point in the topological order is the frontier state of the plan, $S_\Pi$. Figure \ref{figIntervals} shows the solution plan for the robot example presented in section \ref{SectionProblemExample} along with the values assigned to the numeric variables and control parameters. The arrows in Figure \ref{figIntervals} only indicate the order between time points.

\subsection{Heuristic function of NextFLAP}
\label{heuristic_function}

In the previous Section \ref{outline}, we explained how to compute the frontier state of a node in which the heuristic function will be applied. This section is devoted to presenting the design of the heuristic function that is used in NextFLAP, which we will call $h_{\mli{NFL}}$ hereafter.

The purpose of $h_{\mli{NFL}}(n)$ is to estimate the cost of node $n$ measured as the number of actions needed to reach the goal problem $G$ from the frontier state of $n$. As such, we ignore the temporal dimension of the planning problem. Heuristics for temporal planning try to minimize the makespan of the plan (temporal duration from the start of the first action to the end of the last action), specifically in optimal temporal planners. We advocate instead for designing a heuristic that puts the focus on the numeric features of the problem and estimates the plan length based on the number of actions of a plan extracted from a propositional relaxed planning graph. In our experience, using the number of actions is generally a more informative search guidance than the makespan of a plan, even in temporal planning.

$h_{\mli{NFL}}$ is a general-purpose heuristic that allows for cyclic dependencies, and unlike other planners, no additional relaxations are required. The computation of $h_{\mli{NFL}}(n)$ lies in two stages: a) building a Relaxed Planning Graph (RPG) (Section \ref{RPG_construction}) and b) extracting a plan from the RPG (Section \ref{RPG_extraction}).

\subsubsection{Relaxed Planning Graph construction}
\label{RPG_construction}

The RPG of a plan $\Pi$ is built from its frontier state $S_\Pi$. The RPG is a graph on a relaxed version of the planning problem (no delete effects) that alternates fact and action layers. A fact layer contains positive propositions of variables in $P$ and the value intervals of numeric variables in $F$, and an action layer contains actions. The construction of an RPG is as follows:

\begin{itemize}
    \item The first fact layer $F_0$ is the frontier state $S_\Pi$.
    \item An action layer $A_{i + 1}$ contains all actions $a \in A$, such that:
    \begin{itemize}
        \item propositional conditions of $a$ are contained in $F_i$, and
        \item numeric conditions of $a$ are satisfied with some values of the intervals of the variables in $F_i$.
    \end{itemize}
    \item A fact layer $F_{i + 1}$ is determined from $A_{i + 1}$:
    \begin{itemize}
        \item The propositions in $F_{i + 1}$ are all the propositions of $F_i$ plus the newly added propositions by the actions in $A_{i + 1}$.
        \item The values of the numeric variables in $F_{i + 1}$ are calculated in two steps: (1) numeric variables are set equal to the values of the corresponding variable in $F_i$, and (2) the value interval of each variable is extended to include the values achieved by the maximum and minimum assignment effects among all $a \in A_{i+1}$.
    \end{itemize}
\end{itemize}

Since delete effects of actions are disregarded, a layer or level $A_i$ denotes all of the actions that might be applicable in a state that would potentially contain all the facts of $F_{i-1}$. An action layer $A_i$ also includes a \textit{no-op} action for each fact at the prior fact level $F_{i-1}$ to preserve the same facts to the next level $F_{i}$, which indicates that no operation is done over these facts. A layer or level $F_i, i >0$, comprises all the facts (propositions and numeric variables) that could potentially be achievable after the application of the actions in $A_i$. It can thus be easily seen that the RPG grows monotonically.

\begin{figure}[h!]
\centering
\includegraphics[width=\textwidth]{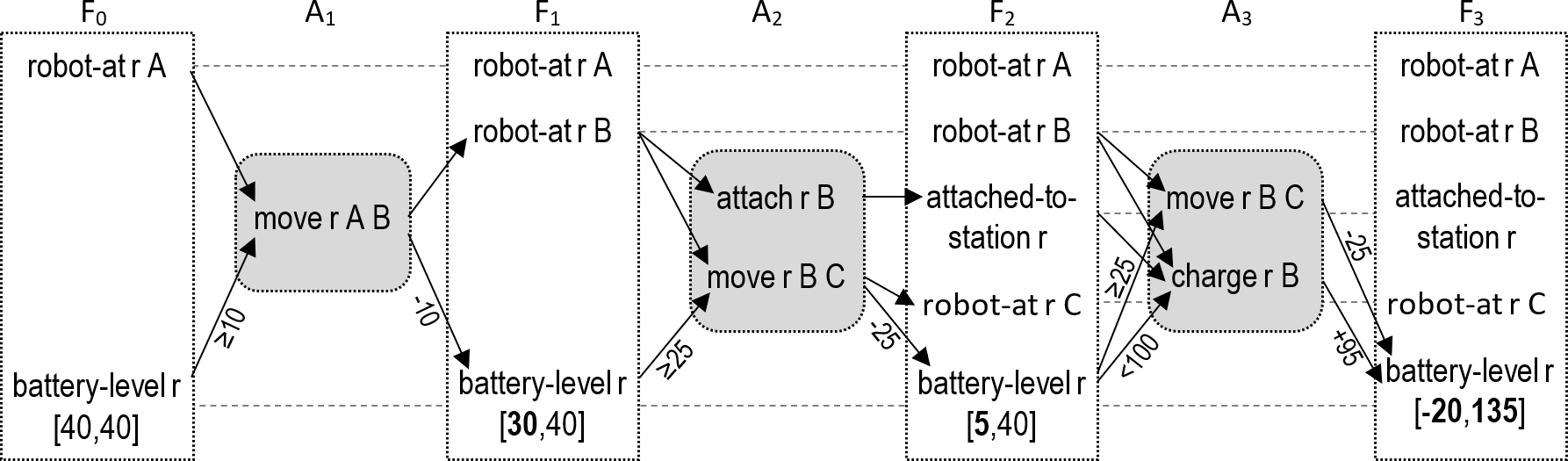}
\caption{RPG for the initial state of the robot example problem.}\label{figRPG}
\end{figure}

Figure \ref{figRPG} shows the RPG for the initial state of the robot example problem (depicted in Figure \ref{figInitialState}). Dotted horizontal lines represent facts that are achieved at one level and that are maintained at subsequent layers (no-op actions). We can observe that the same action, for instance, \texttt{(move r B C)}, appears in action layers $A_2$ and $A_3$. In general, any action in a level $A_i$ can be included in the following levels ($A_j, j > i$), but we only do that if the action widens the value interval of one (or more) numeric variables.

We can also observe how the interval of the variable \texttt{battery-level} changes from $[40,40]$ in $F_0$ to $[-20,135]$ in $F_3$. Due to the variable value bounds can continue to diverge in this way, the RPG expansion needs a well-defined termination condition. This is a downside of the heuristic calculation as it sometimes turns out difficult to determine when to terminate the RPG. In the case that all goal propositions and all goal numeric expressions are satisfied at a layer $F_i$, the RPG is successfully terminated. This is what happens in  Figure \ref{figRPG}: the RPG finishes at layer $F_3$ as the robot reaches the location \texttt{C} with a battery level of 50\% (included in the interval $[-20,135]$).

In other cases, it is not easy to know when to terminate the RPG expansion. Let $n$ be a node of the search tree; the construction of the RPG in node $n$ terminates with failure at the layer $F_i$ if one of the two following conditions holds:

\begin{enumerate}
    \item $F_i$ is equal to the previous fact level $F_{i-1}$, so neither new facts nor new numeric values for the variables can be achieved in the future. When the graph expansion has stagnated, the relaxed problem is unsolvable.
    \item $F_i$ contains the same propositions as $F_{i-1}$ and $h_{\mli{NFL}}(n') < i$, being $n'$ the parent node of $n$. The rationale behind is that $h_{\mli{NFL}}(n) \geq i$ because a plan extracted from the RPG will contain at least one action per level, so when $h_{\mli{NFL}}(n') < i$ holds, the heuristic value of $n$ will never improve the heuristic value of its parent. We impose this stop criterion to avoid an infinite expansion when the numerical (sub)goals are not achievable.
\end{enumerate}
    
In the second case, when the number of levels of the RPG of a node $n$ grows a lot relative to the number of levels of its parent $n'$, we are in one of the following situations:
    
\begin{itemize}
    \item The relaxed problem is unsolvable (as in the case of condition 1).
    \item The plan in node $n$ leads to a solution longer than the one reachable with the plan of $n'$.
    \item The plan in node $n$ leads to a good-quality solution but the heuristic function is not informative and returns higher values than it should.
\end{itemize}

Since we cannot ensure that the problem goals are unreachable from the plan in node $n$, the node is not discardable. Hence we simply assign a high heuristic value to node $n$ so that it is given the least priority during the search. 

Completion of the RPG expansion is guaranteed under the aforementioned criteria, as we demonstrate below.
\begin{proof}
The RPG expansion ends when the objectives are reached. Otherwise, if the problem does not contain numerical variables, a level from which no more propositions can be added (as their number is finite) will be reached. This level is traditionally known as the \textit{fixed point}. The expansion will end at this point according to case 1.

Issues in the completion of the RPG expansion may arise with infinite-domain numerical variables. If a fixed point is not reached in node $n$ (case 2), we set a maximum number of levels to guarantee termination. The value of this limit will be the heuristic value of the parent node of $n$ since the objective is to continue the search through nodes with better heuristic values (nodes that worsen the heuristic value of their parent are explored last). Exceptionally, in the case of the root node, we set a maximum of 100 levels, which turns out to be sufficient for most of the problems solved by NextFLAP.
\end{proof}


\subsubsection{Solution extraction from the RPG}
\label{RPG_extraction}

Having successfully expanded the RPG, the next step is to extract a relaxed solution plan. This is done by regressing through the planning graph. For this we need to define the following functions:

\begin{itemize}
    \item $\textit{propLevel}(p)$: the fact level at which a proposition $p \in P$ first appears in the RPG.
    \item $\textit{reqBound}(v, cond)$. Given a variable $v \in V$ and a numeric condition $cond$ (see Eq. \ref{eq:conditions}), where $v$ participates, it checks if higher ($\uparrow$) or lower ($\downarrow$) values of $v$ are needed to satisfy the condition. This can be easily calculated from the comparator used in $cond$ and from the side of the comparison where $v$ appears. For comparisons of equality ($=$) or inequality ($\neq$) this function returns the symbol $\updownarrow$, which represents that both high and low values may satisfy the condition.
    \item $\textit{varLevel}(v, bound, level)$. Given a numeric variable $v$, a preferred bound ($\uparrow$ or $\downarrow$) and the index of a fact level, it returns the last level before $F_{level}$ where the preferred bound of $v$ (upper ($\uparrow$) or lower ($\downarrow$)) was updated.
\end{itemize}

Algorithm \ref{algoRelaxedPlan} shows how the heuristic value of a plan $\Pi$ is calculated from the information obtained in its RPG. Initially, the problem goals are stored in a priority queue. Goals can be propositional, pairs \textit{(proposition, level)}, or numeric triples \textit{(variable, preferred bound, level)}. Then, these tuples are extracted from the queue (higher levels first). To achieve a subgoal, a producer action is chosen from the corresponding action layer, and the conditions of that action are introduced in the queue. It is important to highlight that the same proposition cannot be inserted in the queue more than once. A numeric variable can be included multiple times, but the preferred limit or the level must be different.
The process ends when the queue is empty. The heuristic value is equal to the number of actions of the relaxed plan.

\begin{algorithm}[ht!]
\caption{Relaxed plan extraction for a plan $\Pi$}\label{algoRelaxedPlan}
\begin{footnotesize}    
\hspace*{\algorithmicindent} \textbf{Require}: $F_i, A_i - \textrm{Fact and action levels of the RPG}$ \\
\hspace*{\algorithmicindent} \textbf{Output}: $h$ - heuristic value of plan $\Pi$ 
\begin{algorithmic}[1]
\State $h \Leftarrow 0$
\State $q \Leftarrow \{(p, \textit{propLevel}(p)), \forall p \in G \}$ \Comment{Propositional goals}
\ForEach{$cond \in G$} \Comment{Numeric goals}
    \ForEach{$v \in cond$} \Comment{Variable participating in the condition}
        \State $bound \Leftarrow \textit{reqBound}(v, cond)$
        \If{$bound = \; \updownarrow$}
            \State $q \Leftarrow q \cup \{(v, \uparrow, \textit{varLevel}(v, \uparrow, \infty)), (v, \downarrow, \textit{varLevel}(v, \downarrow, \infty))\}$
        \Else
            \State $q \Leftarrow q \cup \{(v, bound, \textit{varLevel}(v, bound, \infty))\}$
        \EndIf
    \EndFor
\EndFor
\While{$q \neq \emptyset$}
    \State $e \Leftarrow q$ \Comment{Gets and removes the element from $q$ with the highest level}
    \If{$e = (p, level) \wedge level > 0$} \Comment{Propositional subgoal}
        \State $a \Leftarrow a' \in A_{level} / p \in \texttt{EFF}^+_\vdash(a') \vee p \in \texttt{EFF}^+_\dashv(a')$
        \State $h \Leftarrow h + 1$
    \EndIf
    \If{$e = (v, bound, level) \wedge level > 0$} \Comment{Numeric subgoal}
        \If{$bound = \; \uparrow$}
            \State $a \Leftarrow $ action in $A_{level}$ that increased the most the value of $v$
        \Else
            \State $a \Leftarrow $ action in $A_{level}$ that decreased the most the value of $v$
        \EndIf
        \State $h \Leftarrow h + 1$
    \EndIf
    \If{$level > 1$} \Comment{Conditions of actions in $A_1$ are already fulfilled}
        \ForEach{$p \in \textit{PRE}_{\vdash}(a) \cup \textit{PRE}_{\leftrightarrow}(a) \cup \textit{PRE}_{\dashv}(a)$}
            \State $q \Leftarrow q \cup \{(p, \textit{propLevel}(p))\}$ \Comment{Propositional subgoal}
        \EndFor
        \ForEach{$cond \in \textit{PRE}^n_{\vdash}(a) \cup \textit{PRE}^n_{\leftrightarrow}(a) \cup \textit{PRE}^n_{\dashv}(a)$}
            \ForEach{$v \in cond$} \Comment{Variable in the condition}
                \State $bound \Leftarrow \textit{reqBound}(v, cond)$
                \If{$bound = \; \updownarrow$}
                    \State $q \Leftarrow q \cup \{(v, \uparrow, \textit{varLevel}(v, \uparrow, level))\}$
                    \State $q \Leftarrow q \cup \{(v, \downarrow, \textit{varLevel}(v, \downarrow, level))\}$
                \Else
                    \State $q \Leftarrow q \cup \{(v, bound, \textit{varLevel}(v, bound, level))\}$
                \EndIf
            \EndFor
        \EndFor
    \EndIf
\EndWhile
\end{algorithmic}
\end{footnotesize}
\end{algorithm}

Table \ref{tabRelaxedPlan} shows the relaxed plan (actions are in the second column) obtained for the initial state of the robot example problem. The relaxed plan for the initial situation is usually quite close to the solution plan, so
we use its actions to break the tie in the case that two plans have the same evaluation function value: the plan containing the largest number of these actions in its relaxed plan will be expanded first.

\begin{table}[h!]
\caption{Relaxed plan for the initial state of the robot example problem. $e$ is the element extracted from the queue, $a$ is the producer action and $q$ is the content of the queue.}\label{tabRelaxedPlan}
\footnotesize\begin{tabular}{p{34mm}lp{70mm}}
\toprule
e & a & q \\
\midrule
 &  & \{(battery-level r, $\uparrow$,3), (robot-at r C, 2)\} \\
(battery-level r, $\uparrow$,3) & (charge r B) & \{(robot-at r C, 2), (attached-to-station r, 2), (robot-at r B, 1)\} \\
(robot-at r C, 2) & (move r B C) & \{(attached-to-station r, 2), (robot-at r B, 1)\} \\
(attached-to-station r, 2) & (attach r B) & \{(robot-at r B, 1)\} \\
(robot-at r B, 1) & (move r A B) & $\emptyset$ \\
\bottomrule
\end{tabular}
\end{table}

\subsection{Plan validation using Z3 solver}
\label{Z3}

NextFLAP uses the Z3 Theorem Prover \cite{kn:Moura08}, an awarded and publicly available cross-platform SMT solver developed by Microsoft that supports arithmetic, bit-vector and quantifiers, among other features, and it is widely used for software verification. We use Z3 to validate the consistency of a plan as well as to assign numeric variables the most suitable value among their interval value. Once a solution plan is found, we call Z3 to check its consistency, which implies checking that:

\begin{itemize}
    \item there exists a valid schedule for the actions. For this, it is necessary to choose the start time and the duration of the actions in such a way that all the causal links and orderings are satisfied, and
    \item there exist valid values for the control parameters and duration of actions that allow the satisfaction of the numeric conditions of other actions. Among the set of possible values, Z3 will select the ones that minimize the makespan of the plan.
\end{itemize}

Z3 can solve non-linear fixed-point optimization problems. To model a plan $\Pi = \langle \Delta, OR, CL \rangle$, we have defined the following fixed-point (real numbers with three decimal positions) variables in Z3:

\begin{itemize}
    \item $start(a_i)$: the start time of action $a_i \in \Delta$.
    \item $end(a_i)$: the end time of action $a_i \in \Delta$.
    \item $dur(a_i)$: the duration of action $a_i \in \Delta$.
    \item $cp(c,a_i)$: the value of the control parameter $c$ of action $a_i \in \Delta$. Control parameters can be defined as integers or real numbers so the type of this variable will be defined accordingly.
    \item $startval(v,a_i)$: the value of variable $v \in F$ after being updated at the start time of action $a_i \in \Delta$. 
    \item $endval(v,a_i)$: value of variable $v \in F$ after being updated at the end time of action $a_i \in \Delta$.
\end{itemize}

\noindent, and the following constraints (examples of constraints from the solution plan for the robot example problem shown in Figure \ref{figCausalLinks} are included here):

\begin{itemize}
    \item Initial dummy action. This action, $a_0$, represents the initial state $I$. It ends at time 0 and has an $\epsilon$ duration: $start(a_0) = -\epsilon$, $end(a_0) = 0$, $dur(a_0) = \epsilon$.
    
    \item Timed Initial Literals. Each dummy action $a_i \in \Delta$ representing a TIL must start at time 0: $start(a_i) = 0$. The duration of $a_i$ corresponds to the scheduled time for its effects, which will occur at the end of the action.
    
    \item Each ordering in $OR$ or causal link in $CL$, which establishes an order between the start (end) of one action $a_i$ and the start (end) of another action $a_j$, is translated into a constrain: $start(a_i)$ ($end(a_i)$) $<$ $start(a_j)$ ($end(a_j)$).
    
    \item For each action $a_i \in \Delta$, the following constraints are defined:
    \begin{itemize}
        \item The constrains of $dur(a_i)$ as defined as Equation \ref{eq:duration}.
        For example, the duration of the action \texttt{(charge r B)} is modeled as follows:
        \begin{lstlisting}
dur(charge r B) = cp(percentage, charge r B) + endval(battery-level r, (move r A B)) * endval(battery-level r, (move r A B)) * cp(percentage, charge r B) / 5000.0 
        \end{lstlisting}
        
        Note that the robot's battery level is obtained from the at-end effect of the action \texttt{(move r A B)}, according to the causal links (see Figure \ref{figCausalLinks}).
        
        \item The relationship between the start and end of the action is also modeled: $end(a_i) = start(a_i) + dur(a_i)$.
        
        \item The numeric conditions of $a_i$ as modeled in Equation \ref{eq:conditions}. These constraints relate numeric variables, control parameters and the duration of the action. The values of the variables are taken from the point where they were last updated (information that is stored in the numeric causal links). For example, if variable $v$ is required by a condition in $\textit{Pre}^n_\vdash(a_i)$ and $a_{j\dashv} \xrightarrow{v} a_{i\vdash} \in CL$, then $endval(v,a_j)$ is the value of $v$ used to evaluate the conditions in $\textit{Pre}^n_\vdash(a_i)$. Then, condition \texttt{(at start (>= (battery-level r) (/ (distance B C) 2)))} of action \texttt{(move r B C)} is modeled as follows:
        \begin{lstlisting}
endval(battery-level r, charge r B) >= 25.0
        \end{lstlisting}
        
        \item The numeric effects of $a_i$ are modeled to capture the change in the value of the variables (see Equation \ref{eq:effects}). As in the numerical conditions, the previous value of the variables is obtained from the causal links. Following the example, the effect \texttt{(at end (decrease (battery-level r) (/ (distance B C) 2)))} of action \texttt{(move r B C)} is represented as:
        \begin{lstlisting}
endval(battery-level r, (move r B C)) = endval(battery-level r, charge r B) - 25.0
        \end{lstlisting}
    \end{itemize}
\end{itemize}

\begin{figure}[h]
\centering
\includegraphics[width=\textwidth]{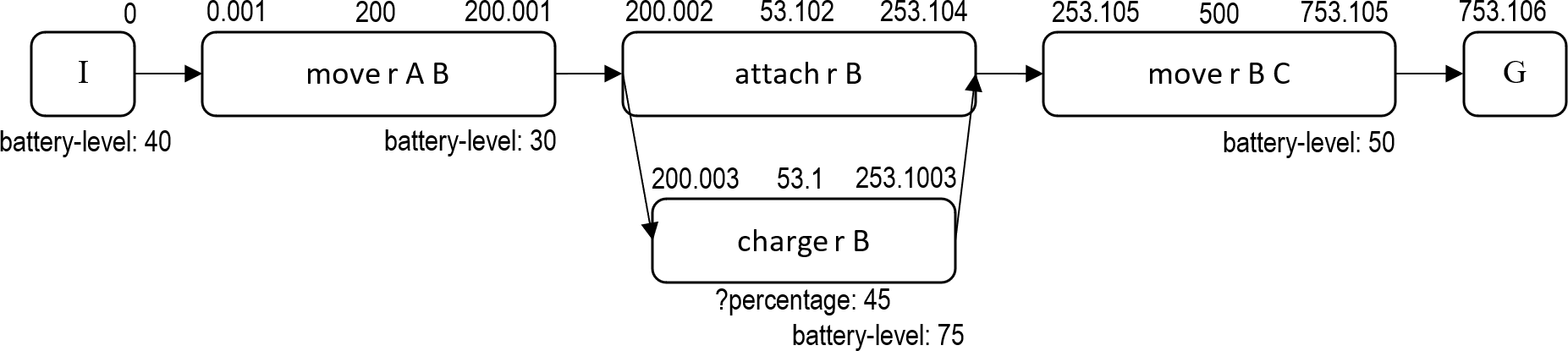}
\caption{Solution plan for the robot example problem after assigning values to numeric variables.}\label{figSolutionPlan}
\end{figure}

Figure \ref{figSolutionPlan} shows the solution plan for the robot example problem after the value assigned to the variables with Z3. It can be observed that the plan makespan is the minimum possible as it only recharges 45\% of the battery. This allows the robot to reach the final location with the minimum battery required (50\%).

We note that, as said before, Z3 is only run on the nodes of the search space that contain a solution plan in order to check its consistency. This delayed execution of Z3 allows the pruning of large portions of the search space without the need to run Z3 on every node of the search space, which would lead to an excessive overhead (as the POPCORN planner showed in its experiments). The pruning of NextFLAP works as follows; a plan that is detected by Z3 as an inconsistent plan is pruned; then, the solver checks whether the parent plan node is also inconsistent, in which case it will also be removed along with all of its successors; the process continues up in the search tree until a valid plan is found.

\subsection{Theoretical properties of NextFLAP}
\label{NextFLAPproperties}

In this section, we discuss the theoretical properties of NextFLAP algorithm regarding soundness and completeness.

Partial-order planning algorithms are guaranteed to be both sound and complete. NextFLAP uses standard POP mechanisms to guarantee the correctness of its solutions: effects and conditions are connected through causal links and any conflict that threatens the integrity of the plan is resolved through traditional threat-solving mechanisms (promotion or demotion). Additionally, the temporal scheduling of the plans as well as the validation of the numerical constraints are carried out using Z3, which is a sound SMT solver\footnote{The soundness of Z3 has been validated through extensive testing and the collective experience of researchers and professionals in the field.}.

As for completeness, NextFLAP uses a standard A* search which, on finite graphs with non-negative edge weights (as is the case), is guaranteed to terminate and be complete. However, the completeness of NextFLAP cannot be ensured because not all possible children of a given node of the search tree are generated.

The method for generating the successor plans of a base plan $\Pi$,  and described in Algorithm \ref{alg:NextFLAP}, is based on the idea described below.

When an action $a$ can be added to $\Pi$, $a$'s conditions must be supported through actions existing in $\Pi$; say $a_{last}$ is the last action inserted in $\Pi$. If none of $a$'s conditions can be supported with the effects of $a_{last}$, then it means $a$ will have been already inserted in an ancestor plan of $\Pi$. Consequently, $a$ will also appear in some of the sibling plans of $\Pi$. 

We leverage this principled idea to constrain the successor plans of $\Pi$ to nodes that introduce an action that can be supported by $a_{last}$ plus nodes that introduce the last action (along with its causal links and orderings) of the sibling nodes of $\Pi$.

This idea is inherited from TFLAP and it dramatically improves efficiency. In practice, TFLAP and NextFLAP never terminated with no solution found for a solvable problem.


\section{Evaluation}
\label{evaluation}

The experimental evaluation pursues three objectives:

\begin{enumerate}
    \item Verify that NextFLAP is competitive with other state-of-the-art planners. To that end, we will compare it with several temporal planners in classical benchmarks with temporal and numerical features.
    \item Test NextFLAP in domains that require expressive temporal and numerical features such as the domains introduced by the planner POPCORN (\cite{kn:Savas16}) which primarily feature actions of variable duration and control parameters.
    \item Show the level of expressiveness that NextFLAP enables, generating a set of planning problems from an extended version of the navigation robot domain that has been used throughout this paper. In addition to concurrency, state-dependent durations, and non-linear expressions, the newly added features are TILs and duration-dependent effects.
\end{enumerate}

The following subsections depict the results obtained in each of these points, respectively.

All the experiments were performed in an i7 computer with 16 GB of memory. Each experiment was limited to 30 minutes of wall clock time. Only the first plan returned by the planners was considered in the evaluation.

\subsection{Classical temporal domains}
\label{CT_domains}

Out of the planners analyzed in Section \ref{sectionRelatedWork}, we chose LPG-td, TDF and OPTIC for comparison in classical temporal domains. Planners such as ITSAT, SGPlan, TLP-GP, and YAHSP3 were discarded because of their low level of expressiveness. MIPS-XXL is an outdated planner that exhibits a lower performance. As commented in section \ref{SubsectionCurrentPlanners}, POPCORN is no longer available, and besides it is not as efficient as OPTIC. Finally, TAMER has a series of limitations that make it difficult to use in classical benchmarks, namely no handling of type hierarchies; \textit{increase} and \textit{decrease} effects must be modeled using \textit{assign}; and it requires an initial value for all possible numerical variables, even for pointless variables as defining the distance between an airport and itself: \textit{flying\_distance(airport0, airport0)}).

As for domains, we chose six temporal and numerical domains from the IPC\footnote{\url{https://github.com/potassco/pddl-instances}}: the time version of \textit{Depots}, \textit{Driverlog} and \textit{Zenotravel}, from the IPC 2002, and the time version of \textit{Pipesworld-tankage} from IPC 2004. Also from the IPC 2004, we selected the temporal version of the \textit{Airport} domain with time windows, which defines Timed Initial Literals. Finally, we picked the \textit{Elevator} domain (temporal, with numeric fluents) from IPC 2008. 

\begin{figure}[ht!]
\centering
\includegraphics[width=0.93\textwidth]{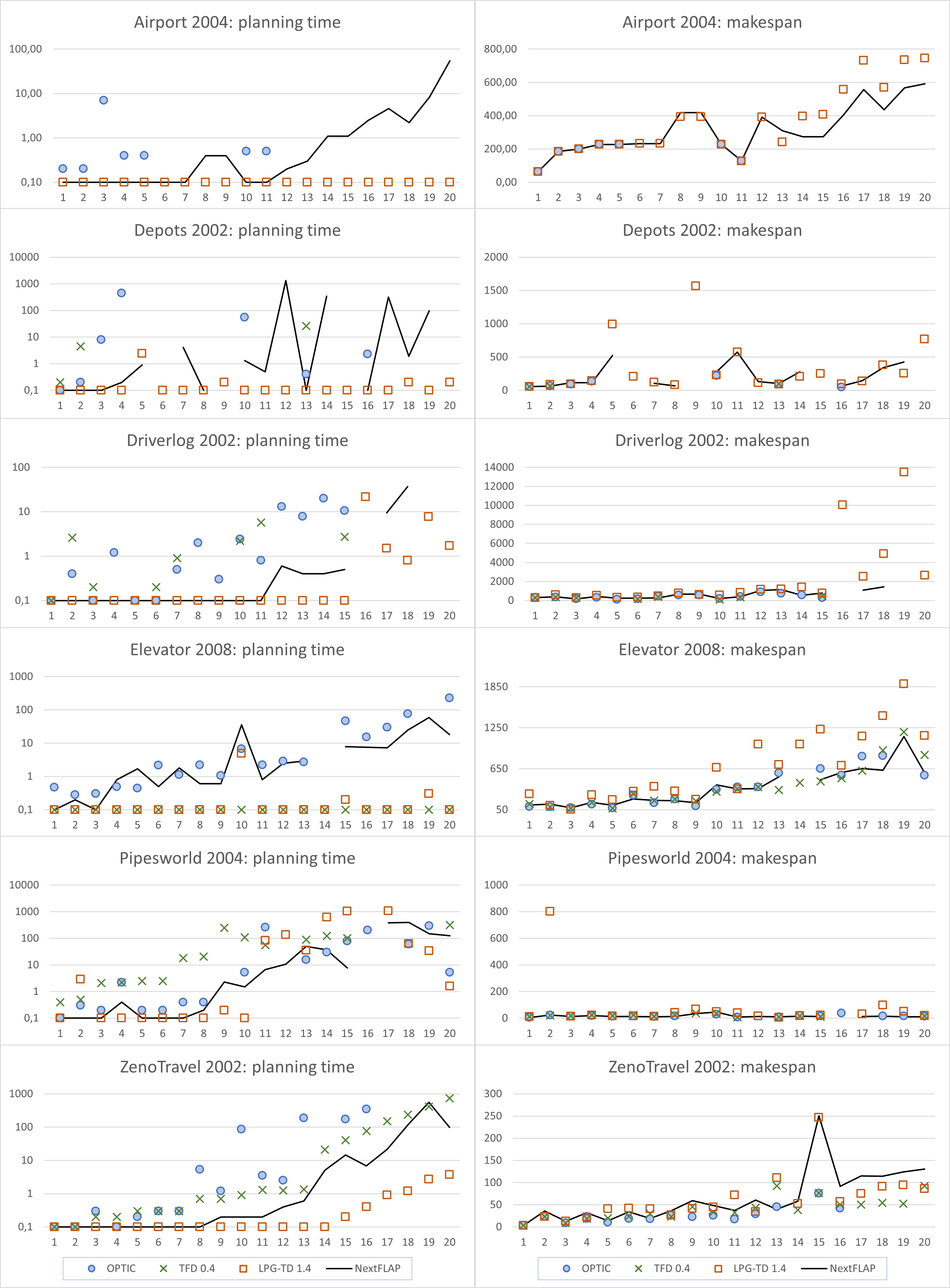}
\caption{Comparison between OPTIC, TFD, LPG and NextFLAP in classical temporal domains. Times are in seconds.}
\label{figClassicResults}
\end{figure}

The results can be observed in Figure \ref{figClassicResults}. In terms of coverage, NextFLAP solved 93\% of the 120 problems, below LPG-td, which solved 99\%, but outperforming OPTIC and TFD, which solved 66\%.

LPG-td is undoubtedly the fastest planner but, except for the ZenoTravel domain, it tends to produce worse quality solutions. OPTIC, on the other hand, usually needs more time and memory to find a solution, but plans are of better quality, except for the Elevator domain. TFD usually performs slower than NextFLAP, except in the Elevator domain where it works very well. The quality of the plans is similar.

Overall, we can conclude that NextFLAP is competitive with other existing planners. It presents a good balance between performance and solution quality. However, in large-size problems, since validating plans with Z3 is time-consuming, it may turn out to scale worse than other approaches.

\subsection{Domains with control parameters}
\label{CP_domains}

In this section, our objective is to test NextFLAP in planning problems that require expressive temporal and numeric features. We will compare the performance of NextFLAP against the planner OPTIC as it is the most versatile planner for this type of domain. POPCORN is the only planner able to handle control parameters, but it requires a CPLEX library that is no longer in use.

The control parameters domains are taken from the repository of the POPCORN planner\footnote{\url{https://github.com/Emresav/popcorn/tree/master/planner/domains}}. Given that OPTIC is not able to handle control parameters, this comparison is carried out by discretizing the control parameter choices available to OPTIC. The discretized problems are related and similar to the original ones, but the discretization imposes both additional
constraints (the possible values of the control parameters are limited) and a simplification (the branching factor is made finite). In the tested domains, these limitations do not impede finding solutions to the problems posed.

\textbf{Airplane-Cargo}. This domain manages the loading and unloading of planes between various airports, as well as refueling through tanker trucks that obtain fuel from refinery tanks. Planes can fly at two different speeds, depending on whether they want to minimize travel time or fuel consumption. The complexity of the problems is increased by adding more objects (tankers, planes, airports and refineries) and goals to accomplish (cargos at their destination). This domain requires duration inequalities and control parameters to decide the amount of the tank to fill, which may affect the duration of the action. This amount ranges from 10 to 25000 liters which, for the aim of comparison with OPTIC, we discretized with increments of 500 liters (starting from 10): $10, 500, 1000, \dots, 25000$.

\textbf{2D-AUV-Power}. This domain, based on the Kongming AUV domain \cite{kn:Hui2008}, is a navigation task for an autonomous underwater vehicle (AUV), equipped with a motor to drive horizontal movement. The AUV can take samples whenever the $x$ position is in the range of the sample destination. The movements of the AUV consume battery, which can be recharged by both a fuel generator and solar panels. The complexity of this experiment grows by increasing the sample destinations. This domain includes duration inequalities and actions with a control parameter, which affects their duration and their numerical effects. For the comparison with OPTIC, we discretized AUV movements in increments of 10 units ($0, 10, 20, \dots, 100$) and battery operations in increments of 20 units: $1, 20, 40,\dots, 200$.

\textbf{Cashpoint}. The goal consists of purchasing various items while maintaining a minimum amount of cash. The basic actions (buy with cash, withdraw money and move between locations) are extended to include multiple currencies, allowing new currencies to be obtained using an exchange bureau. The complexity of the problems grows as new objects (items, shops, banks, exchange offices, currencies) and objectives are added. The duration of the actions is fixed. Only two operators require control parameters: we discretized the money that can be withdrawn with increments of 5 ($20, 25, 30, \dots, 250$), as well as the currencies exchanges ($20, 25, 30, \dots, 500$).

\textbf{Procurement}. This domain is about finding a plan to manufacture final products, which require different amounts and types of raw materials to be procured from a store and intermediate products to be produced at a workshop. Materials can be purchased in a single action, selecting the numbers of each of the materials available at the supplier to be included in the order. The complexity of each instance is increased by extending the depth of the bill of materials tree. Action durations are fixed. Except for the actions of moving and delivering the final products to the customer, all of them have a control parameter that represents the number of items to produce or supply. We discretized it in 10-unit increments: $1, 10, 20, \dots, 100$.

\textbf{Terraria-Capacity}. It is based on a 2D-adventure video game, called Terraria\footnote{\url{https://terraria.fandom.com/wiki/Beds}}. The objective of this domain is to find a plan to collect raw materials and produce intermediate products to get a final product. It is similar to the \textit{Procurement} domain, but it additionally includes a capacity constraint that limits the total amount of raw material procured. The complexity of this problem is determined by increasing the final product types and amounts, and by decreasing the capacity limit of raw materials. The purpose of this test is to introduce a constraint that links multiple control parameters within a single action (there are actions with up to 5 control parameters). These parameters were discretized trying to keep 10 possible values for each of them.

\textbf{Rovers}. In this domain, presented in IPC'02\footnote{\url{http://www.cs.toronto.edu/aips2000}}, a group of rovers must analyze various rock and soil samples and take images of the surface of a planet. To do this, the rovers must navigate between different points in the surface, take samples, calibrate the camera and take pictures, and communicate the information to the landing platform (lander). This classical domain has been extended with actions to recharge the battery of a rover from a charging station, discretized in 10\% increments ($0, 10, 20, \dots, 50$) and to recharge a station with solar panels, discretized in increments of 5 units ($0, 5, 10, \dots, 35$).

\begin{figure}[ht!]
\centering
\includegraphics[width=0.89\textwidth]{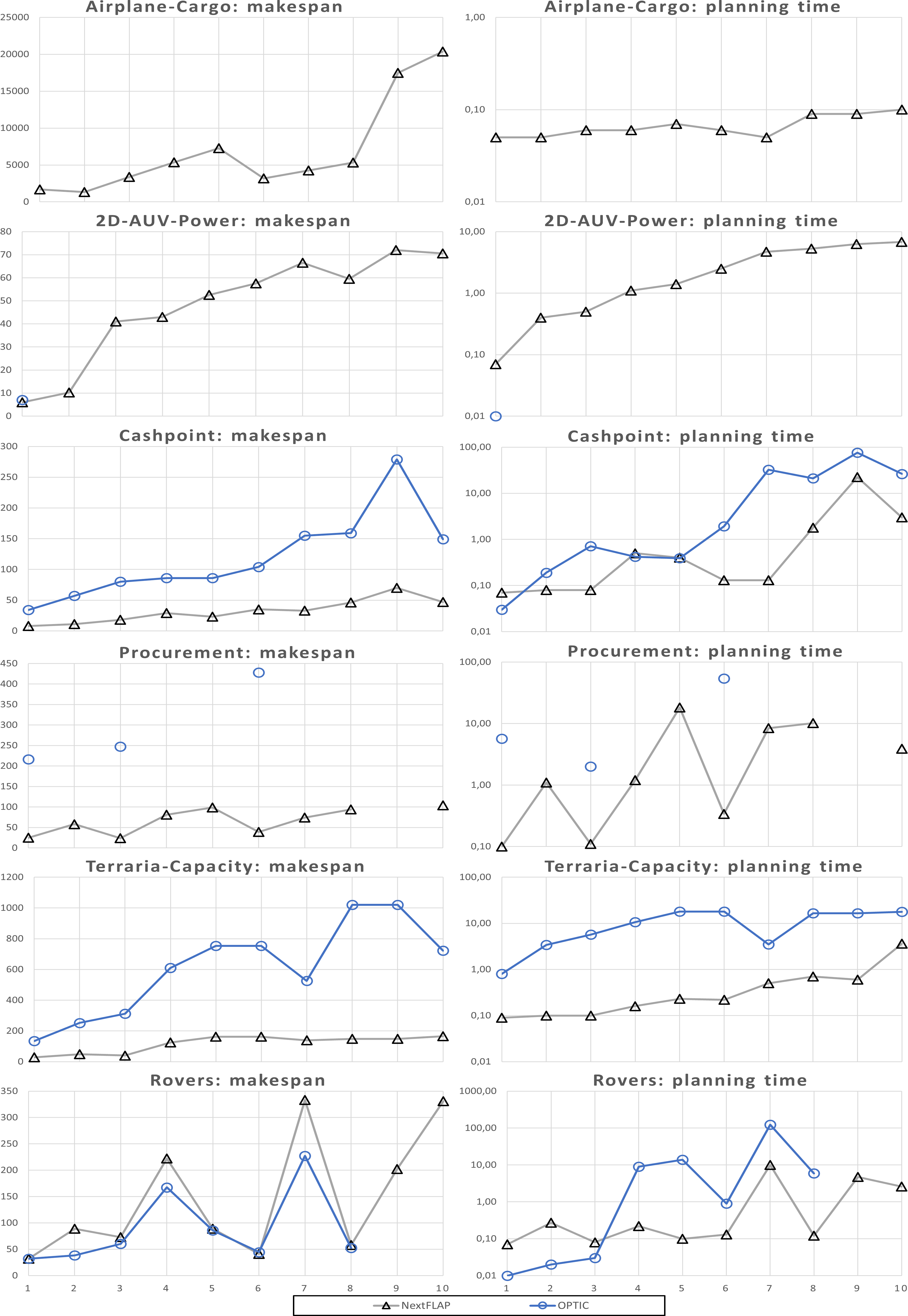}
\caption{Comparison between NextFLAP and OPTIC. Times are in seconds.}
\label{figAllResults}
\end{figure}

Results for these domains are shown in the Figure \ref{figAllResults}. We can observe that OPTIC performs very poorly in the \textit{Airplane-Cargo} and \textit{2D-AUV Power} domains, solving only one problem of the \textit{2D-AUV Power} domain in 0.01 secs., while NextFLAP requires 0.07 secs. NextFLAP, however, can solve the 10 problems of this domain, none of them taking more than 6.8 secs. One of the reasons that may explain the bad performance of OPTIC in the \textit{Airplane-Cargo} is that the makespan-oriented heuristic of OPTIC is not a good guide in a domain that presents such high values of plan makespan. Concretely, for the first problem file, NextFLAP finds a plan of makespan 1690, and the initial heuristic value of OPTIC starts at 6000, taking 10 min. to get the value down to 2500.

Differently, OPTIC shows a better behaviour in the \textit{Cashpoint} domain. In average, the makespan of the plans returned by OPTIC is 3.89 times longer than NextFLAP plans. The \textit{Procurement} domain is more challenging for OPTIC as it only solves three problem instances. Both planners agree that problems 1, 3, and 6 are the easiest to solve. Problem instance \#9 is not included in the graphics as none of the two planners could solve it.

Interestingly, OPTIC exhibits a fairly consistent behaviour in the \textit{Rovers} domain, returning a solution plan of equal or better quality than NextFLAP for the 8 problem instances that was able to solve. Specifically, it obtains in average plans that are 17\% shorter. As for the computation time, we can observe that both planners scale similarly. Regarding the \textit{Terraria-Capacity} domain, we can see that NextFLAP clearly outperforms OPTIC in both makespan and planning time.

\subsection{Extension of the robot domain}
\label{extended_robot}

As commented before, we extended the robot navigation domain presented in Section \ref{SectionProblemExample} to include new temporal and numeric features. This new domain, which we will refer to as the \textit{Water Tanks}, exemplifies the rich characteristics and functionalities that are required in realistic domains.

The \textit{Water Tanks} features one or multiple robots whose mission is to fill tanks with water up to a certain level. For this purpose, the robots can grab barrels, fill them with water to the extent they deem appropriate, and then empty the contents of the barrels into the tanks. Robots consume energy in every operation such as grabbing and dropping a barrel, filling and emptying a barrel, moving between locations with and w/o a barrel, etc. As in the original domain of Section \ref{SectionProblemExample}, there is a docking station to recharge the battery and the robot must be attached to the station during the recharging operation.

This domain includes most of the features we want to model: \textbf{control parameters} (like the amount of water to fill a barrel), \textbf{variable durations} (the duration of filling a barrel, which depends on the amount of water or the percentage to charge the battery), \textbf{non-linear functions} (the duration of the charge action is modeled as in Eq. \ref{eqChargingTime}), \textbf{numeric goals} (get the tanks filled with water up to a certain level), \textbf{Timed Initial Literals (TILs)} (the water taps are not available until a certain time), \textbf{state-dependent duration} (the duration of the robot's movements depends on how much weight it is carrying) and \textbf{concurrency} (the robot can only recharge its battery while being attached to the docking station).

When we run this domain with OPTIC, we observed it struggled to solve the problems and was not able to handle two or more of the temporal features simultaneously. Particularly, OPTIC has not a powerful mechanism to handle numeric variables; action durations can only be defined within a constant interval (e.g. $[1,100]$); instances with state-dependent durations are particularly hard, and combined with duration inequalities makes it not work at all. For all these reasons, we decided to define a \textbf{simplified version} with the aim of comparing NextFLAP against OPTIC: the \texttt{fill\_barrel} action was discretized with different amounts of water: 1, 2, 5, 10, 15, 20, 25, 30, 40, 45, 50. The duration of each of these actions was set equal to the corresponding amount of water. Likewise, we discretized the \texttt{charge} actions to model the non-linear charging time (not supported by OPTIC): we defined multiple actions, one for each combination of current battery level and percentage to charge (in 10\% increments). The duration of these actions is then a fixed value that we calculated according to Eq. \ref{eqChargingTime}. Finally, we set a fixed duration equal to $10$ for all action movements.

Table \ref{ResultsWaterBarrelRobot} shows the results obtained for OPTIC and NextFLAP in the simplified version. The size of the instances increases from one robot, one barrel and one tank to fill with water in problem $\#1$ to three robots, three barrels and six tanks in $\#10$.

\begin{table}[ht!]
\begin{center}
\begin{minipage}{0.65\textwidth}
\caption{Makespan and planning time (in seconds) for the 10 problems in the simplified \textit{Water Barrel Robot} domain.}\label{ResultsWaterBarrelRobot}
\begin{tabular}{lcccc}
 & \multicolumn{2}{c}{OPTIC} & \multicolumn{2}{c}{NextFLAP} \\
\cmidrule(lr){2-3}
\cmidrule(lr){4-5}
 Problem & Makespan & Time & Makespan & Time \\
\midrule
1 & 26 & 0.18 & 31 & 0.07 \\
2 & 81 & 1.83 & 56 & 1.4 \\
3 & 176 & 7.02 & 151 & 0.08 \\
4 & 243 & 9.9 & 221 & 0.27 \\
5 & \multicolumn{2}{c}{-} & 171 & 0.09 \\
6 & \multicolumn{2}{c}{-} & 226 & 0.12 \\
7 & \multicolumn{2}{c}{-} & 196 & 0.8 \\
8 & \multicolumn{2}{c}{-} & 256 & 0.3 \\
9 & \multicolumn{2}{c}{-} & 361 & 1.5 \\
10 & \multicolumn{2}{c}{-} & 291 & 36.0 \\
\bottomrule
\end{tabular}
\end{minipage}
\end{center}
\end{table}

In the simplified version, we can see that the makespan of the plan found by OPTIC for the first problem instance is 5 time units shorter than the one found by NextFLAP. This is because OPTIC allows the barrel to be emptied while recharging the battery. On the contrary, NextFLAP cannot execute two actions that modify the same numeric variable (the battery level in this case) simultaneously. Then OPTIC is only able to solve three more instances within the 30-minute timeout, producing longer plans than NextFLAP.

Finally, we performed two more experiments with the full version of the \textit{Water Tanks} domain:

\begin{enumerate}
\item We evaluated the novel SMT validation mechanism of NextFLAP, where validation is performed at the end and then propagated backwards, against the method used in POPCORN that validates each node with the SMT solver. The results are shown in the columns labeled 'Validation at end' and 'Validation at each node', respectively, in Table \ref{ResultsWaterComplete}. As expected, the additional cost of applying the validator on each node slows down the search to the point that it is unable to find a solution to the problem instance \#10 within the deadline (30 minutes). The validation mechanism does not appear to have much effect on the plan quality; we can say the makespan of the plans is similar in both approaches with some variations in the largest-size problems.
    
\item We also compared the performance of NextFLAP when solving the original domain (column 'Validation at end' in Table \ref{ResultsWaterComplete}) versus the discretized version (last column in Table \ref{ResultsWaterComplete}). The discretized version is more difficult to handle as it significantly increases the number of actions and consequently the branching factor of the search tree. This highlights the need to reason natively with control parameters and other numerical/temporal features.
\end{enumerate}

\begin{table}[ht!]
\begin{center}
\begin{minipage}{1\textwidth}
\caption{Makespan and planning time (in seconds) for the 10 problems of the full version of the  \textit{Water Tanks} domain. The first and second columns under the label 'Original domain' contrast the two validation methods. The third column shows the results with a discretized version of the domain.}
\label{ResultsWaterComplete}

\begin{tabular}{lcccccc}
 & \multicolumn{4}{c}{Original domain} & \multicolumn{2}{c}{Discretized domain} \\
\cmidrule(lr){2-5}
\cmidrule(lr){6-7} 
 & \multicolumn{2}{c}{Validation at end} & \multicolumn{2}{c}{Validation at each node} & \multicolumn{2}{c}{Validation at end} \\
\cmidrule(lr){2-3}
\cmidrule(lr){4-5}
\cmidrule(lr){6-7}
 Problem & Makespan & Time & Makespan & Time & Makespan & Time \\
\midrule
1 & 51 & 0.07 & 51 & 0.13 & 32 & 0.2  \\
2 & 93 & 1.4 & 93 & 1.6 & 58 & 0.06 \\
3 & 172 & 0.08 & 172 & 0.36 & 152 & 22.5  \\
4 & 259 & 1.8 & 261 & 11.1 & \multicolumn{2}{c}{-} \\
5 & 212 & 0.09 & 212 & 0.7 & 172 & 0.1 \\
6 & 232 & 0.13 & 232 & 1.7 & 227 & 6.7 \\
7 & 273 & 0.8 & 273 & 5.3 & \multicolumn{2}{c}{-} \\
8 & 283 & 0.4 & 323 & 2.2 & \multicolumn{2}{c}{-} \\
9 & 450 & 2.5 & 400 & 59.6 & \multicolumn{2}{c}{-} \\
10 & 540 & 300.2 & \multicolumn{2}{c}{-} & \multicolumn{2}{c}{-} \\
\bottomrule
\end{tabular}
\end{minipage}
\end{center}
\end{table}

NextFLAP solves all the 10 problem instances of the complete version, where we can observe that makespan grows almost linearly. However, the complexity of the problem grows rapidly, as well as the computation times. The large time spike of problem instance $\#10$ confirms this fact. All in all, NextFLAP exhibits excellent behaviour being to the best of our knowledge the only planner in the state of the art capable of dealing with this type of expressive and complex temporal-numeric planning problems.


\section{Conclusions and future work}
\label{conclusions}

In this paper, we introduced NextFLAP, a flexible planner that supports most of the temporal and numeric features that can be modeled in the planning language PDDL 2.2 (except for continuous effects). The planner also handles control parameters which, along with the specification of flexible action duration and non-linear numeric conditions and effects, allows for a wide variety of real-world physical properties to be modeled.

To allow this level of expressiveness, NextFLAP follows a hybrid approach that combines a forward partial-order planner with a numeric constraint optimizer, the Z3 SMT solver. The numeric restrictions on the variables, the duration of the actions and the control parameters are propagated within the plans using an interval-based relaxation, which is also used in the heuristic evaluation of the plans. The Z3 solver is responsible for checking that a feasible assignment of values to numeric variables exists and for selecting the optimal values to minimize the plan makespan. 

Among the most popular planners, only OPTIC is capable of approaching the proposed level of expressiveness. We compared the performance of our approach with OPTIC using discretized control parameters over a range of varied domains that feature all the modeling temporal and numeric capabilities. The results show that NextFLAP has better coverage on the tested domains and generates good-quality plans. According to the results, we can also confirm that the Z3 constraint solver overhead is not a decisive factor in the performance of NextFLAP.

We highlight that AI planning approaches are increasingly used in real-world projects that need highly flexible systems to select, coordinate and schedule actions. This applies to many industrial environments, logistic problems, space applications, and in general to any application whose operation depends on the efficient use of temporal and numerical resources. Especially relevant is the use of control parameters that allow modeling actions with infinite domain variables that represent physical magnitudes.

As for future work, we would like to extend the expressiveness of NextFLAP to handle continuous effects. This would allow us to address very realistic planning problems where variables modify their values as a function of time. We are also interested in investigating alternatives for heuristic evaluation in temporal-numeric domains in order to optimize other metrics beyond the plan makespan as well as improve the efficiency and quality of the solutions.

\section*{Acknowledgements}
This work is supported by the Spanish AEI PID2021-127647NB-C22 project and EU ICT-48 2020 project TAILOR (No. 952215) and EU-H2020 project AIPlan4EU (101016442).





\end{document}